\documentclass[11pt,a4paper]{article}

\usepackage[margin=15mm]{geometry}

\usepackage[T1]{fontenc}
\usepackage{lmodern}
\usepackage{microtype}

\usepackage{amsmath}
\usepackage{amssymb}
\usepackage{amsfonts}
\usepackage{amsthm}

\usepackage{graphicx}
\usepackage{xcolor}
\usepackage{caption}
\usepackage{booktabs}
\usepackage{multirow}

\usepackage{algorithm}
\usepackage{algpseudocode}

\usepackage{authblk}
\usepackage{cite}

\usepackage{tikz}
\usepackage{comment}
\usetikzlibrary{arrows.meta,patterns}

\usepackage{graphicx}
\usepackage{array}

\newcommand{\plotpanel}[2]{%
    \parbox[c]{\linewidth}{%
        \raggedright
        \textbf{#1}\par
        \vspace{1pt}
        \includegraphics[width=\linewidth]{#2}%
    }%
}

\usetikzlibrary{positioning}

\usepackage{calrsfs}

\def\nab{\nabla}

\def\ep{\epsilon}

\theoremstyle{definition}

\graphicspath{{figures/}}

\title{\textsc{VFA: Variance-Feedback Accelerator}}

\author[1]{Sothea Has}
\author[2]{Hiroshi Horii}

\affil[1]{Research and Innovation Center, Institute of Technology of Cambodia, Russian Federation Blvd., P.O. Box 86, Phnom Penh, Cambodia}
\affil[2]{Université Côte d’Azur, CNRS, Observatoire de la Côte d’Azur, Laboratoire Lagrange, Nice, France}

\begin{document}

\maketitle

\begin{abstract}

Training neural networks efficiently while maintaining predictive performance remains a fundamental challenge in deep learning. In this work, we propose the Variance-Feedback Accelerator (VFA), a simple and lightweight approach designed to accelerate gradient-based training without replacing the underlying optimization algorithm. Unlike conventional methods that modify the optimizer itself, VFA acts as a plug-in accelerator that can be combined with existing optimizers, including stochastic gradient descent (SGD) and Adam. The proposed approach uses the temporal evolution of weight variances across network layers as a feedback signal to adaptively adjust the learning rate during training. By incorporating information from weight dynamics into the optimization process, VFA aims to improve training efficiency while preserving or even enhancing predictive performance. We conduct numerical experiments across different regression and classification tasks, neural network architectures, and optimization settings. The results show that VFA can accelerate the training of conventional optimizers by up to 11 times, as measured by the time required to reach 95\% of the maximum validation performance achieved by the corresponding conventional optimizer, while maintaining high predictive performance and, in some cases, achieving improved final model performance. Moreover, VFA exhibits robustness to weight initialization scales, consistently accelerating training even under less favorable initial weight-variance conditions. These findings highlight the potential of weight-variance feedback as a simple yet effective approach to accelerating neural network training across different optimization algorithms. Furthermore, VFA opens a promising direction for future research into more efficient optimization methods for large language models (LLMs), where reducing training time and computational costs remains a major challenge.

\end{abstract}
\section{Introduction}

Deep neural networks have achieved remarkable success across a broad range of machine-learning tasks. However, their practical effectiveness depends critically on the efficiency of the algorithms used to train them. As network architectures become increasingly deep and parameter spaces more complex, reducing the computational cost of training while maintaining effective learning dynamics remains a central challenge. Stochastic gradient descent (SGD) and its variants provide the foundation for training modern neural networks, while adaptive methods such as Adam have improved the flexibility of parameter updates by incorporating information from previous iterations. Despite their widespread adoption, however, conventional optimization algorithms can require substantial numbers of iterations to reach satisfactory solutions, and their convergence behaviour can be sensitive to learning-rate selection and the nonhomogeneous dynamics of network parameters. These challenges motivate the investigation of complementary mechanisms that can accelerate existing optimization procedures without necessarily replacing their underlying update rules.

The development of gradient-based optimization has followed several important directions. Early approaches, including momentum-based optimization introduced by Polyak \cite{Polyak1964} and accelerated gradient methods developed by Nesterov \cite{Nesterov1983}, demonstrated that incorporating information from previous iterations can improve optimization trajectories. Subsequent adaptive methods extended this principle by adjusting learning rates according to the historical behaviour of gradients. AdaGrad adapts parameter-wise learning rates using accumulated squared gradients \cite{Duchi2011}, while Adam combines estimates of first- and second-order gradient moments to regulate parameter updates \cite{Kingma2015}. These methods have become widely used in deep learning because they accommodate differences in gradient magnitudes and provide practical alternatives to manually tuned global learning rates. Nevertheless, their effectiveness is not uniform across learning settings. Previous investigations have identified convergence limitations in Adam \cite{Reddi2018} and differences in generalization behaviour between adaptive methods and conventional SGD \cite{Wilson2017}. Such observations suggest that there remains gaps for mechanisms capable of improving the training dynamics of existing optimizers.

An important characteristic of deep neural networks is the nonhomogeneous statistical behaviour of their parameters across different layers. The distribution of weights within a layer may evolve throughout training, reflecting changes in the internal parameter configuration as the network learns. The relevance of parameter statistics has long been recognized in neural network initialization. Xavier initialization controls the variance of initial weights to facilitate signal propagation through successive layers \cite{Glorot2010}, while He initialization extends this principle to networks employing rectified activation functions \cite{He2015}. Similarly, Batch Normalization uses batch-level statistics to normalize intermediate activations and improve the stability of network training \cite{Ioffe2015}. Although these methods explore different aspects of neural network behaviour, they collectively demonstrate that statistical properties can provide useful information for controlling and understanding the dynamics of deep architectures.

The importance of layer-specific information has also motivated optimization methods that account for differences between network layers. Layer-wise Adaptive Rate Scaling (LARS) adjusts effective learning rates according to the relative norms of parameters and gradients within individual layers \cite{You2017}. Similarly, Layer-wise Adaptive Moments for Batch Optimization (LAMB) incorporates layer-wise scaling into adaptive moment estimation to facilitate large-batch training of deep neural networks \cite{You2020}. These approaches demonstrate the benefits of exploiting layer-specific information when regulating parameter updates. However, they incorporate layer-wise adaptation directly into their respective optimization procedures. This motivates a different research direction: rather than designing another optimizer with a distinct update rule, can an independent component exploit additional statistical information about network parameters to accelerate the training of different existing optimizers?

Variance provides a potentially useful perspective for investigating this question, although its interpretation depends on the quantity being considered. In particular, stochastic-gradient variance characterizes the variability of gradient estimates, whereas weight variance describes the dispersion of parameter values within a network layer. These quantities capture different aspects of the learning process. Balles and Hennig \cite{Balles2018}, for example, investigated the role of stochastic-gradient variance in determining adaptive update magnitudes and provided insights into the behaviour of Adam. Their work illustrates how statistical information associated with gradients can be exploited in adaptive optimization. In contrast, the temporal evolution of weight variance within individual layers provides information about the changing distribution of model parameters themselves. Whether fluctuations in this layer-wise statistic can be used as an independent feedback mechanism to accelerate existing gradient-based optimization algorithms remains an important question.

A theoretical perspective on the role of weight variance in neural
network optimization was developed in our preceding analysis of
stochastic gradient descent (SGD) dynamics
\cite{horii2026optimal}. By approximating the training
process through a continuous-time stochastic framework, we established
a connection between the quasi-stationary distribution of network
parameters and their initialization distribution using
Kullback--Leibler divergence. Under a locally quadratic approximation
of the loss landscape and a quasi-stationary regime, this analysis
yields an upper bound on the expected loss and identifies an optimal
initialization condition: the variance of the initial weight distribution should match the averaged variance of the weights at the
quasi-steady state. This result provides a mathematical basis for
understanding how the scale of the parameter distribution relates to
the loss attained during training. Numerical experiments further
indicate that this variance condition can be relevant not only at the
network level but also at the individual-layer level. However, the
relationship is not uniformly observed across architectures,
highlighting the importance of the assumptions underlying the
theoretical analysis.

These findings raise a broader question: can the statistical
evolution of network parameters be used not only to guide
initialization, but also to regulate optimization throughout
training? Initialization determines the initial scale of the weights,
whereas their distribution continues to evolve as the optimizer
updates the parameters. Consequently, a suitable initial scale alone
does not provide a mechanism for responding to subsequent changes in
the parameter distribution. In particular, the observed relationship
between layer-wise weight variance and optimization performance
motivates the use of variance as a dynamic feedback signal. This
perspective leads us to consider an optimization strategy that
monitors the evolution of weight variance within individual layers
and uses this information to adapt their learning rates during
training.

The main contributions of this work are threefold. First, motivated by the theoretical relationship between weight variance and expected loss, we develop a variance-feedback perspective on neural network optimization, extending the role of weight variance beyond parameter initialization to the optimization process itself. Second, we introduce the \textbf{Variance-Feedback Accelerator} (VFA), a general-purpose framework that exploits the temporal evolution of layer-wise weight variance to adapt learning rates while retaining the underlying optimizer update mechanism. Third, we conduct an extensive empirical investigation of VFA across various optimizers, neural network architectures, and hyperparameter configurations. Despite its simplicity, the experimental results demonstrate that integrating VFA into existing optimization algorithms can substantially accelerate training, achieving speedups of 3--9$\times$ in regression tasks and up to 11$\times$ in classification tasks when combined with Adam across both shallow and deep model architectures.



\section{Method}
\subsection{Theoretical aspects}
In this section, we provide the main theoretical aspects for our variance feedback algorithm. We first consider SGD, which is one of the most widely adopted and basic optimization algorithms. In addition, SGD is denoted as a discretized recurrence equation for an optimized parameter in ML. Its time evolution is driven by the loss function gradient, and the step size is defined by the learning rate $\alpha>0$. If we assume $\alpha$ is sufficiently small on minibatch learning, then we can obtain a stochastic differential equation (SDE), expressed as follows:
\begin{equation}
dW_t = -\nabla L(W_t)\,dt+\sqrt{\ep\Sigma}\,dB_t.
\label{eq:SDE}
\end{equation}
where $\epsilon = a / b$, with $b$ being the batch size, $L$ being the loss function, and $\Sigma$ being the noise covariance. In addition, here, $B_t$ denotes a standard multidimensional Wiener process, and $\sqrt{\epsilon\Sigma}$ denotes the matrix square root of the diffusion covariance matrix. Under the small regime of $\ep$, the SGD can be seen as an SDE with the Wiener process. Thus, by using Ito calculus, we can derive the Fokker-Planck equation for the SGD framework. The Fokker-Planck equation allows us to describe the evolution of the probability distribution function over time, which is useful for understanding the distributional dynamics of weights in SGD. It is given by

\begin{equation}
\label{eq:first_fokker_eq}
\frac{\partial p(W,t)}{\partial t}
=
\sum_i
\frac{\partial}{\partial w_i}
\left[
p(W,t)\frac{\partial L(W)}{\partial w_i}
\right] +\frac{\ep}{2}
\sum_{i,j}
\frac{\partial^2}
{\partial w_i \partial w_j}
\left[
\Sigma_{ij}(W)p(W,t)
\right].
\end{equation}

Equation~\eqref{eq:first_fokker_eq} encodes the dynamics of the weight distribution function and is useful for understanding its behavior. Note that we used Gaussian noise to derive the Fokker-Planck equation, and this noise comes from the gradient error between the true gradient and the gradient on the minibatch learning. Our theory is developed around the quasi-convergence of SGD. Therefore, a usual assumption for the existence of such a state is required and stated in the following part. We first assume that around the deep local minimum, the loss function is well approximated by a quadratic form, which is given by
\begin{equation}
\label{eq:quasi_loss}
    L(W)=\frac{1}{2} W^{T}AW,
\end{equation}
where $A$ is positive definite, $\nabla L(W)=AW$, and $\nabla L(0)=0$. Without loss of generality, we assume that the minimum loss is at $W$ = 0. Through this assumption, we can describe Gibbs-like quasi-steady state distribution, and it makes sense when the loss function is smooth and the stochastic process reaches a low-variance quasi-stationary distribution around a deep local minimum\cite{mandt2017stochastic}. Moreover, within the small regime of learning rate, the exit time from the local minimum is very long \cite{kramers1940brownian}. Then, we assume that the SGD dynamics remain near a local minimum for sufficiently long times to form a quasi-stationary distribution. It is given by solving the Fokker-Planck equation when we assume the distribution converges to a steady state after exploring the state space long enough, under isotropic variance, i.e., $\Sigma=\sigma^2 I$. At the quasi-steady state, the probability density becomes approximately independent of time,
\begin{equation}
\frac{\partial p(W,t)}{\partial t}\simeq 0.
\end{equation} 
By applying this condition on \eqref{eq:first_fokker_eq}, we obtain the following equation:
\begin{equation}
	\nab p(W) = -p(W)\frac{2}{\ep \sigma^2}\nab L.
\end{equation}
Therefore, the solution of the weight distribution function is given by
\begin{equation}\label{eq:ss}
	p(W)=C_{1,\text{loc}}e^{-\frac{2bL(W)}{\alpha\sigma^2}}.
\end{equation}
Here, we use $\ep=\alpha/b$ as already described, and $C_{1,\text{loc}}$ is a normalized constant for a distribution for one local minimum. This formula contains the structure of the loss function and output softmax function through the loss function $L$. 

\subsection{Variance-Feedback Acceleration Algorithm}
In our previous study \cite{horii2026optimal}, we derived an optimal condition for the variance of Gaussian weight initialization under the locally quadratic and quasi-steady SGD regime by minimizing KL-divergence between the initial Gaussian distribution $\mathcal{N}(0,\sigma_0^2)$ to the quasi-steady state distribution obtained in~\eqref{eq:ss}. The optimal condition for $\sigma_0^2$ is given by
\begin{equation}
\sigma_0^2 = \overline{V}(W),
\label{eq:previous_optimal_variance}
\end{equation}
where $\overline{V}(W)$ denotes the averaged weight variance at the quasi-steady state. This condition indicates that an initialization whose variance already matches the quasi-steady variance provides an efficient starting point for SGD. Our previous numerical experiments also suggested that, when the system satisfies the assumptions underlying the theoretical framework, the weight variance tends to approach a particular value during training from different Gaussian initialization variances. Moreover, initialization near the theoretically optimal variance resulted in faster optimization and slightly improved predictive performance compared with conventional initialization in the considered shallow network models \cite{horii2026optimal}. Figure~\ref{fig:opt_scale} below illustrates the intuition of performance of the optimization process in terms of initialization variance.
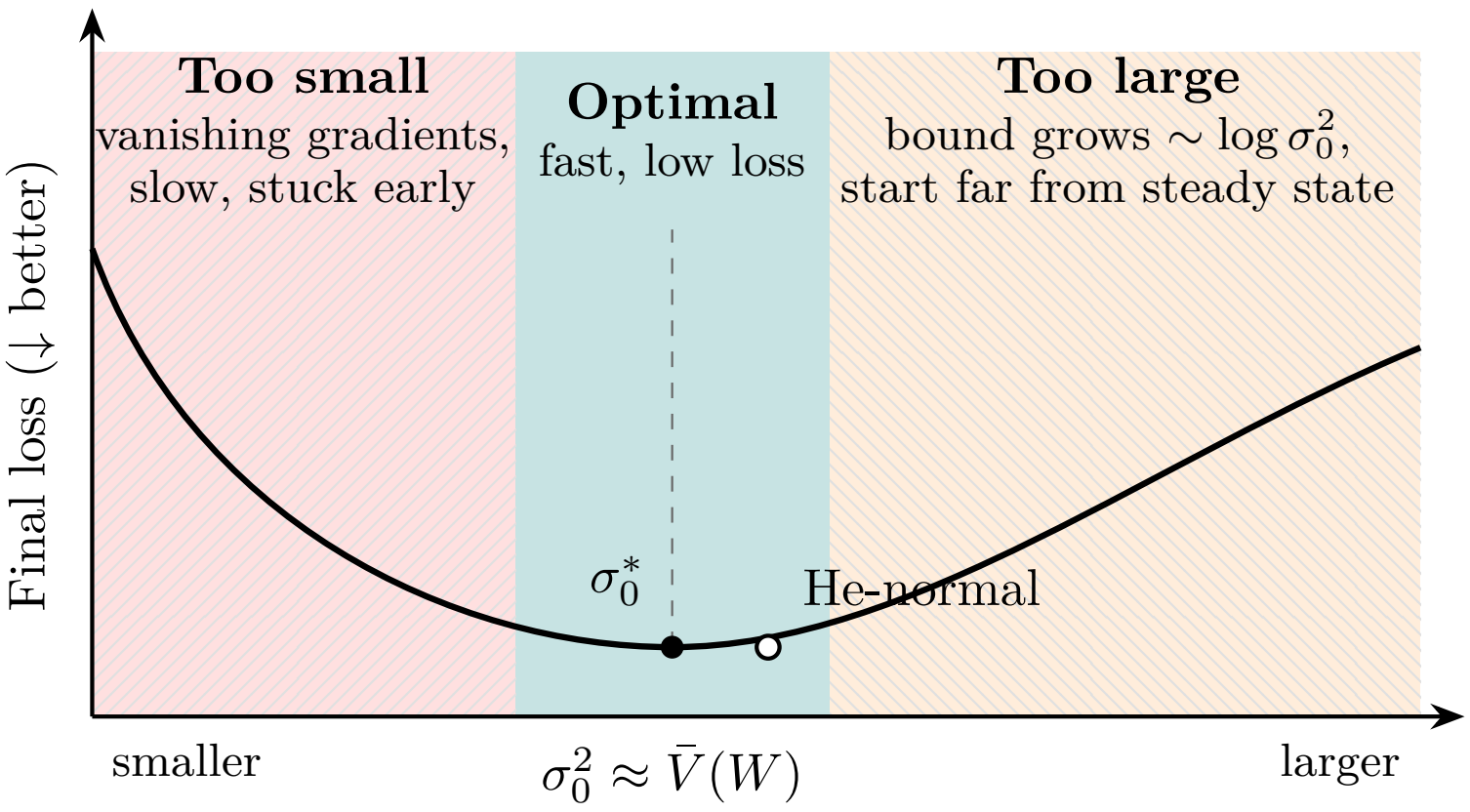
\begin{figure}[!h]
\centering
\begin{tikzpicture}[>=Stealth, font=\small]

  \def\H{4.5}   
  \def\W{9.0}   
  \def\xa{2.87} 
  \def\xb{5.00} 
  \def\xs{3.93} 

  \fill[red!12]    (0,0)   rectangle (\xa,\H);
  \fill[teal!22]   (\xa,0) rectangle (\xb,\H);
  \fill[orange!14] (\xb,0) rectangle (\W,\H);
  \fill[pattern=north east lines, pattern color=black!12] (0,0)   rectangle (\xa,\H);
  \fill[pattern=north west lines, pattern color=black!12] (\xb,0) rectangle (\W,\H);

  \draw[->, thick] (0,0) -- (\W+0.3,0);
  \draw[->, thick] (0,0) -- (0,\H+0.3);
  \node[rotate=90, anchor=south] at (-0.1,\H/2) {Final loss ($\downarrow$ better)};

  \draw[very thick]
    (0,3.17) .. controls (0.65,1.33) and (2.45,0.47) .. (\xs,0.47)
             .. controls (5.56,0.47) and (7.2,1.75)  .. (\W,2.5);

  \draw[dashed, black!60] (\xs,0.47) -- (\xs,3.3);
  \fill (\xs,0.47) circle (2.2pt);
  \draw[thick, fill=white] (\xs+0.65,0.47) circle (2.2pt);
  \node[anchor=south east] at (\xs-0.05,0.62) {$\sigma_0^{*}$};
  \node[anchor=south west] at (\xs+0.75,0.62) {He-normal};

  \node[align=center] at (1.43,3.95)
    {\textbf{Too small}\\[-1pt]\footnotesize vanishing gradients,\\[-2pt]\footnotesize slow, stuck early};
  \node[align=center] at (3.93,3.95)
    {\textbf{Optimal}\\[-1pt]\footnotesize fast, low loss};
  \node[align=center] at (6.95,3.95)
    {\textbf{Too large}\\[-1pt]\footnotesize bound grows $\sim\log\sigma_0^2$,\\[-2pt]\footnotesize start far from steady state};

  \node[anchor=north west] at (0,-0.05)    {\footnotesize smaller};
  \node[anchor=north east] at (\W,-0.05)   {\footnotesize larger};
  \node[anchor=north]      at (\xs,-0.05)  {$\sigma_0^2\approx\bar V(W)$};
  \node[anchor=north]      at (\W/2,-0.65) {}; 

\end{tikzpicture}
\caption{An intuitive diagram of the optimal range for initialization scale $\sigma_0^2$ in neural network training.}
    \label{fig:opt_scale}
\end{figure}
These theoretical and numerical observations motivate us to use the time evolution of the weight variance itself as an accelerator of the optimization dynamics. In this paper, rather than determining the optimal variance prior to training, we continuously monitor the statistical variance of the weights during optimization. Although the theoretical motivation is based on SGD in the small-learning-rate regime, the same variance-feedback idea can also be used with other optimization methods. We therefore use this temporal change in variance as an online feedback signal to accelerate the learning process.
For each layer $\ell$, we define the temporal variance-feedback signal as
\begin{equation}
R_{\ell,t}=\frac{|V_{\ell,t}-V_{\ell,t-1}|}{\alpha(V_{\ell,t-1}+\delta)},
\label{eq:variance_feedback}
\end{equation}
where $\delta>0$ is a small constant for numerical stability. The absolute value allows the feedback signal to capture the magnitude of the variance change independently of whether the variance increases or decreases. We then use this signal as learning-rate scaling, defining by
\begin{equation}
r_{\ell,t}=\min\left\{r_{\max},\exp(cR_{\ell,t}^{d})\right\},
\label{eq:feedback_scale}
\end{equation}
where $c>0$ and $d>0$ control the strength and shape of the feedback response. Also, the exponential form is introduced as a practical choice so that the scaling factor approaches one as the temporal variance change becomes small. In particular, $R_{\ell,t}\rightarrow0$ gives $r_{\ell,t}\rightarrow1$, and the learning rate therefore returns to its original value. Moreover, the upper bound $r_{\max}$ is introduced as a practical threshold for an excessively large learning rate to avoid an unstable optimization process. Using this scaling factor, the effective learning rate for layer $\ell$ is defined as
\begin{equation}
\alpha_{\ell,t}=\alpha r_{\ell,t}.
\label{eq:effective_learning_rate}
\end{equation}
The complete procedure is summarized in Algorithm~\ref{alg:variance_feedback}.

\begin{algorithm}[!h]
\caption{Layer-Wise Variance-Feedback Optimization}
\label{alg:variance_feedback}
\begin{algorithmic}[1]
\Require Base optimizer $\mathcal{O}$, base learning rate $\alpha$, feedback parameters $c,d$, maximum scale $r_{\max}$, and $\delta>0$
\State Initialize network parameters $W_0$
\For{each layer $\ell$}
    \State $V_{\ell,0} \gets \operatorname{Var}(W_{\ell,0})$
\EndFor
\For{$t=0,1,\ldots,T-1$}
    \State Compute the minibatch gradient at $W_t$
    \For{each layer $\ell$}
        \If{$t=0$}
            \State $r_{\ell,t} \gets 1$
        \Else
            \State $V_{\ell,t} \gets \operatorname{Var}(W_{\ell,t})$
            \State $R_{\ell,t} \gets \dfrac{|V_{\ell,t}-V_{\ell,t-1}|}{\alpha(V_{\ell,t-1}+\delta)}$
            \State $r_{\ell,t} \gets \min\left\{r_{\max},\exp(cR_{\ell,t}^{d})\right\}$
        \EndIf
        \State $\alpha_{\ell,t} \gets \alpha r_{\ell,t}$
        \State Set the learning rate of layer $\ell$ in optimizer $\mathcal{O}$ to $\alpha_{\ell,t}$
    \EndFor
    \State Update $W_{t+1}$ using one step of optimizer $\mathcal{O}$
\EndFor
\end{algorithmic}
\end{algorithm}

\section{Numerical results}

In this section, 
We evaluate the VFA algorithm on regression tasks using the Abalone \cite{abalone_1} and Auto MPG \cite{auto_mpg_9} datasets, and classification tasks using MNIST and CIFAR-10. For classification, we use a fully connected neural network (DNN3) for MNIST and two convolutional neural networks (CNN2 and VGG) for CIFAR-10. We consider three weight initialization conditions: He normal initialization and Gaussian initialization with standard deviations $\sigma_0=0.01$ and $\sigma_0=1.0$. We use fixed VFA parameters: $c=3$, $d=1$ (the sensitivity to these hyperparameters will be discussed in the later Section~\ref{sec:sensitivity}), and $r_{\max}=10$. All experiments are performed for 1000 epochs with five independent random seeds, and the resulting learning curves are averaged over these runs.
\subsection{Results of regression problems}
\begin{figure}[!tbp]
\centering

\begingroup

\setlength{\tabcolsep}{0pt}
\renewcommand{\arraystretch}{1.0}

\begin{tabular}{
    @{}
    >{\centering\arraybackslash}m{0.04\linewidth}
    @{\hspace{0.005\linewidth}}
    >{\centering\arraybackslash}m{0.315\linewidth}
    @{\hspace{0.005\linewidth}}
    >{\centering\arraybackslash}m{0.315\linewidth}
    @{\hspace{0.005\linewidth}}
    >{\centering\arraybackslash}m{0.315\linewidth}
    @{}
}

&
{He normal}
&
{$\sigma_0=0.01$}
&
{$\sigma_0=1.0$}

\\[5pt]

\rotatebox{90}{\textbf{Abalone}}

&
\plotpanel{a}{
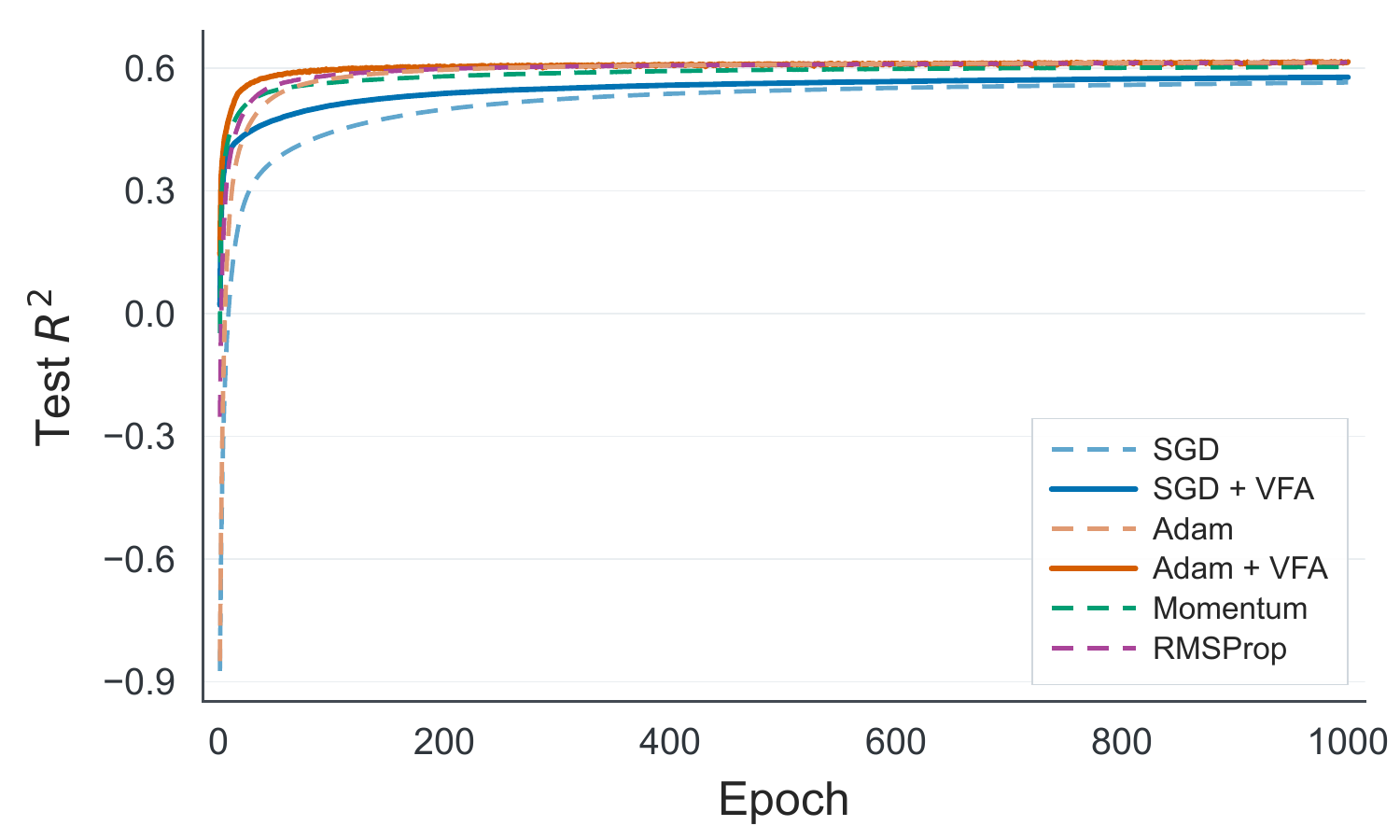
}

&
\plotpanel{b}{
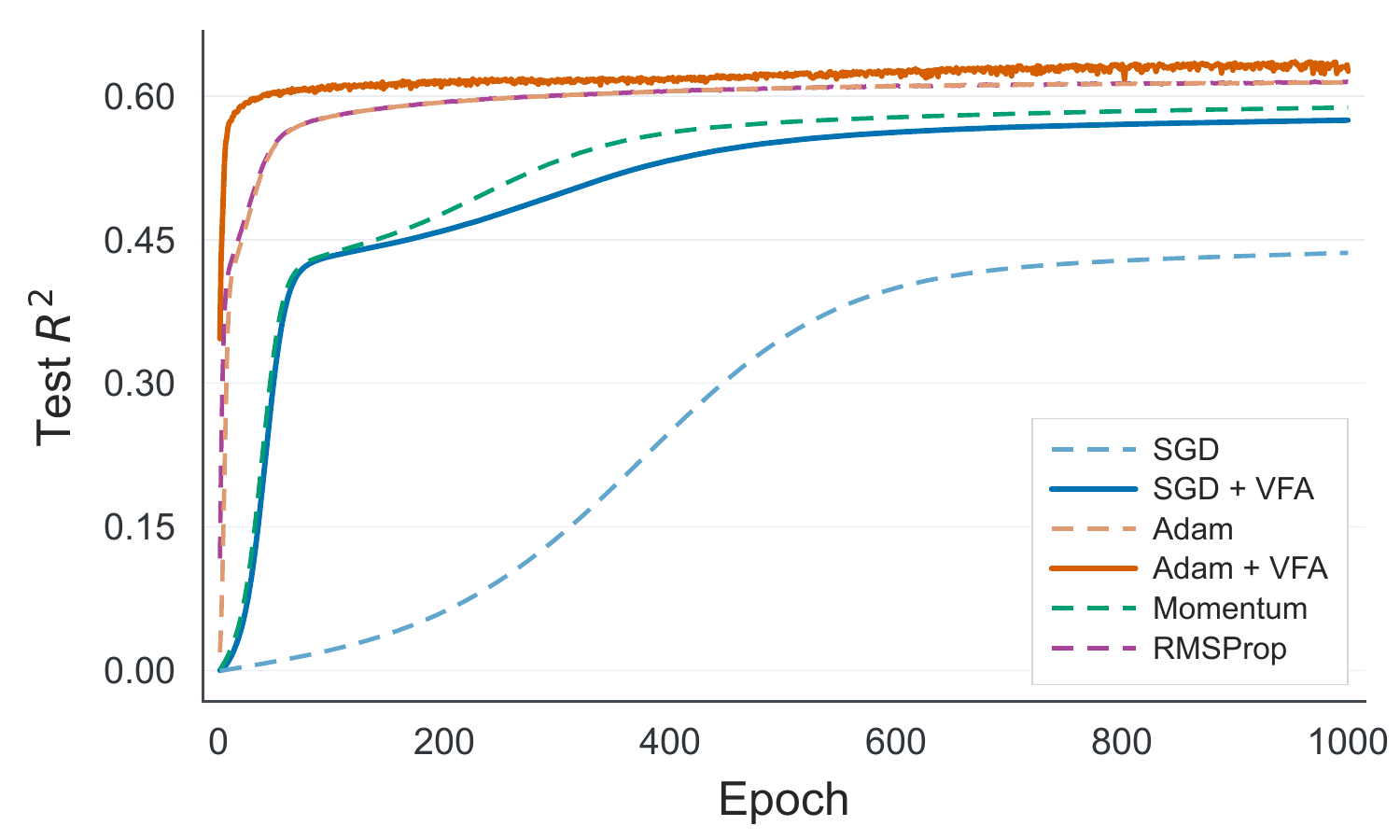
}

&
\plotpanel{c}{
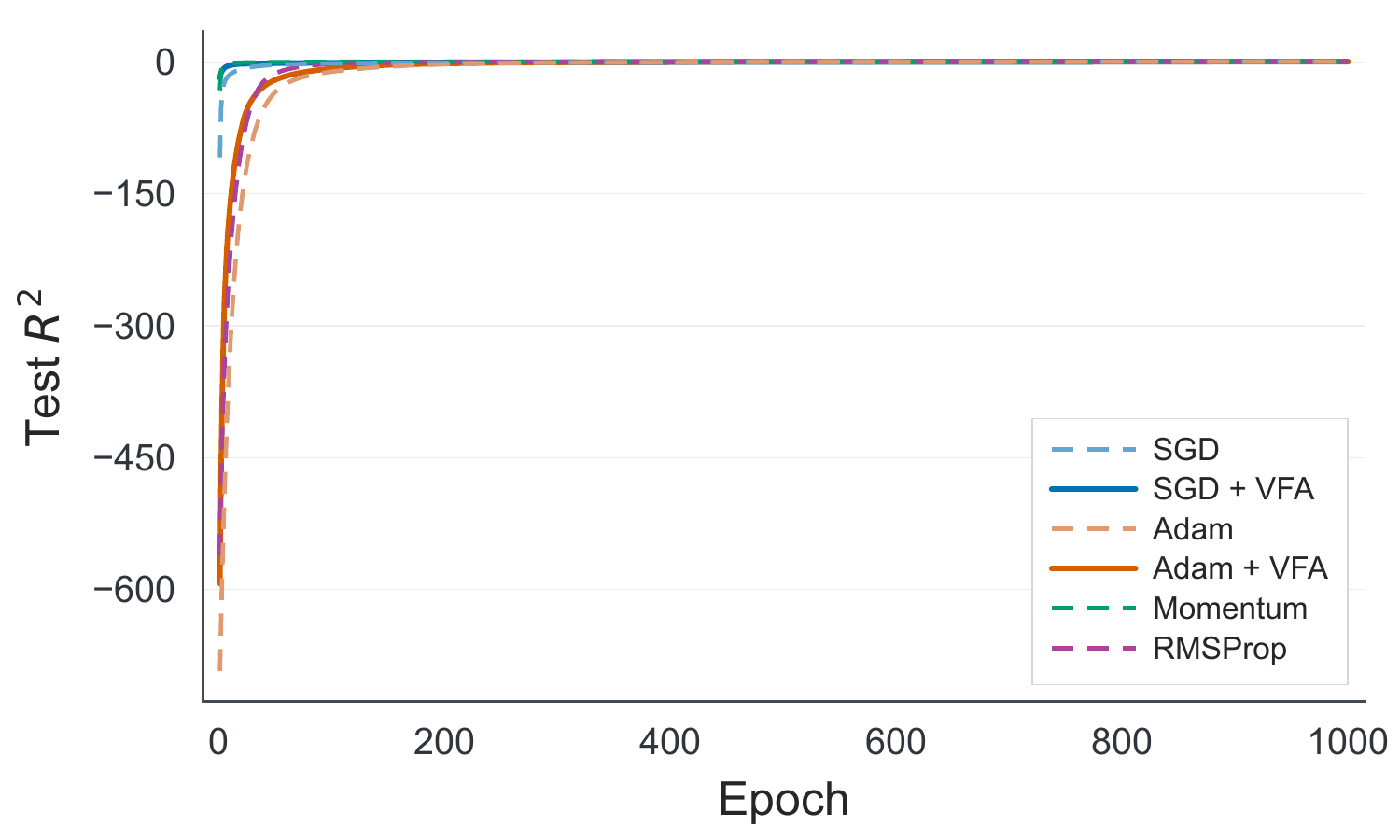
}

\\[8pt]

\rotatebox{90}{\textbf{Auto MPG}}

&
\plotpanel{d}{
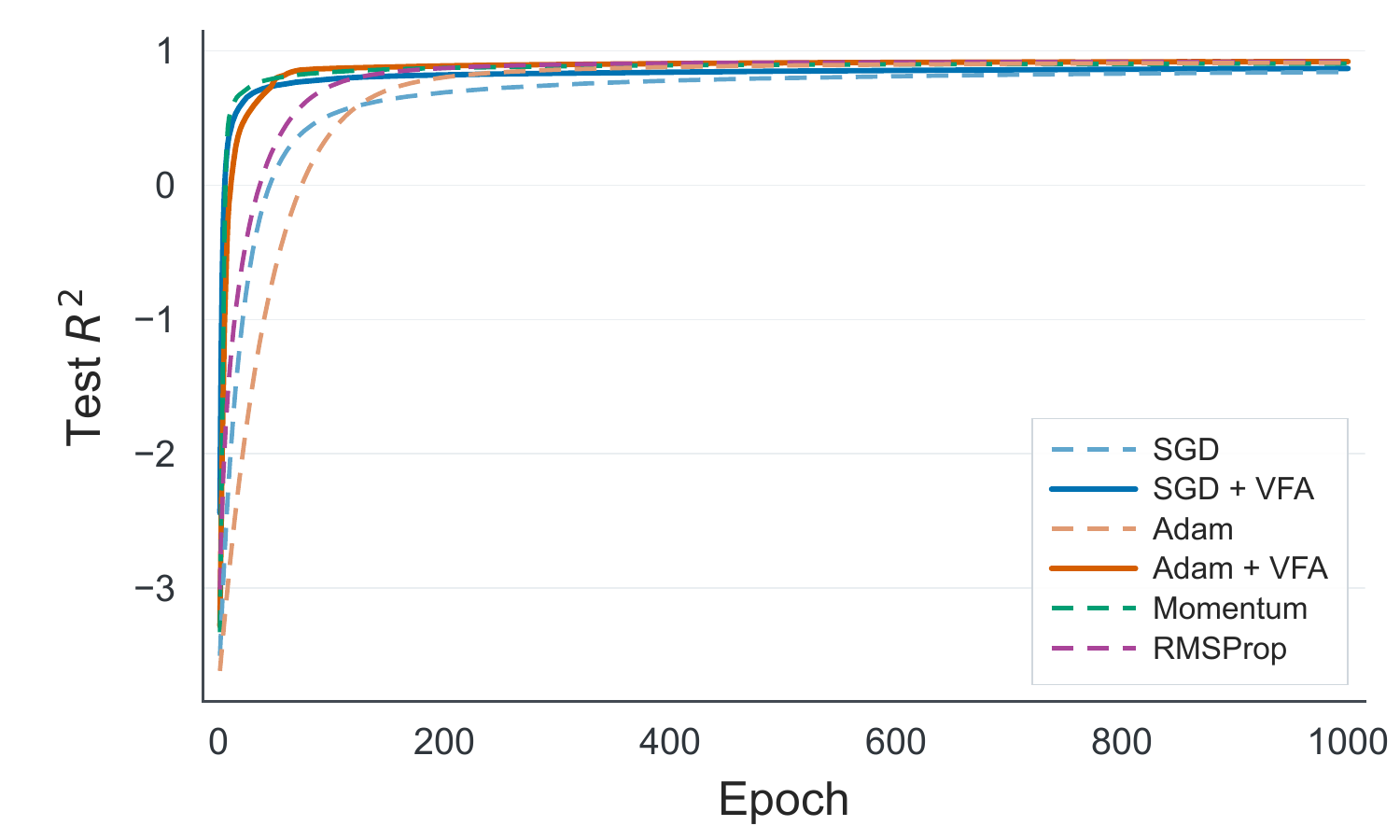
}

&
\plotpanel{e}{
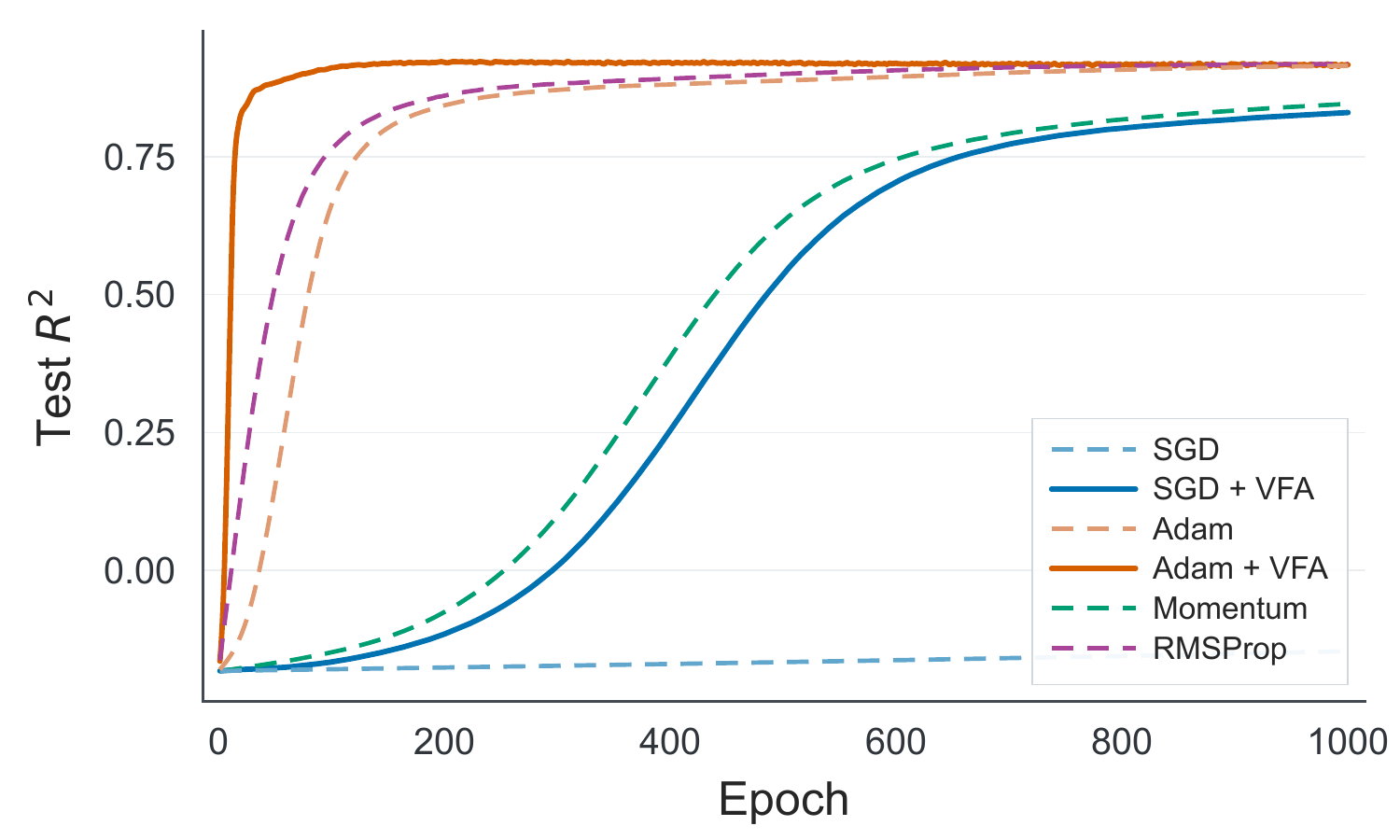
}

&
\plotpanel{f}{
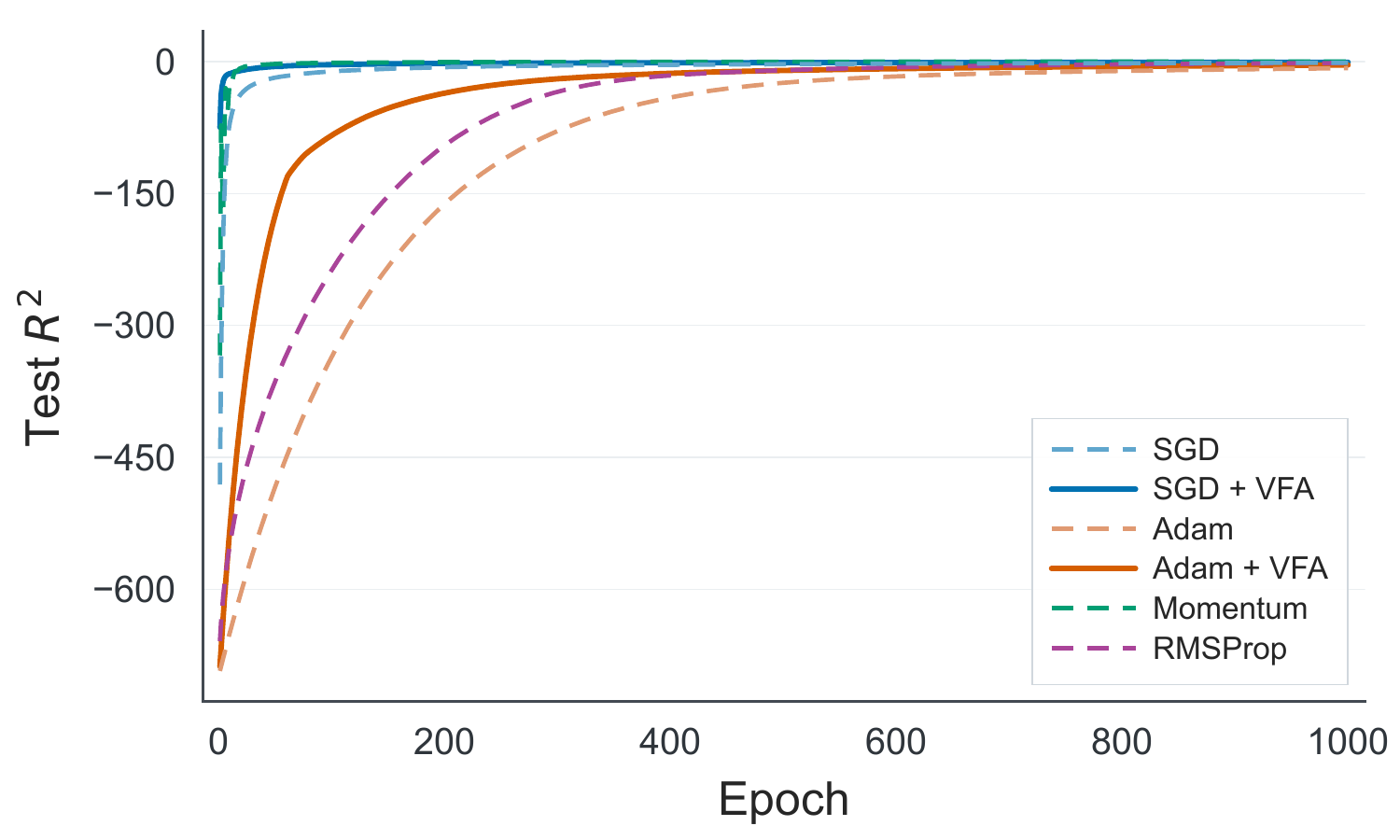
}

\end{tabular}

\endgroup

\caption{
\textbf{Regression performance under different
initialization conditions.}
Results of test $R^2$ for (a-c) Abalone and (d-f) Auto MPG. Curves represent averages over five training seeds.
Solid lines denote the performance for SGD and Adam with variance feedback acceleration algorithm, while dashed lines denote conventional optimizers. Left panels show the result of He normal intialization, the center panels show the result of $\sigma_0=0.01$, and the right panels show the result of $\sigma=1.0$
}

\label{fig:regression}

\end{figure}

We first evaluate the performance of the proposed VFA algorithm on regression tasks using two benchmark datasets: Abalone and Auto MPG. The Abalone dataset contains various physical measurements of abalone, with the objective of predicting the number of rings from these measurements. In contrast, the Auto MPG dataset comprises several vehicle characteristics, including horsepower, weight, and origin, with the objective of predicting fuel efficiency, measured in miles per gallon (MPG). Figure~\ref{fig:regression} shows the evolution of test $R^2$ as a function of the training epoch. Panels (a-c) correspond to Abalone, while panels (d-f) correspond to Auto MPG, under three different weight initialization conditions. The results compare SGD and Adam with and without the VFA algorithm, together with conventional Momentum and RMSProp optimizers. Overall, the final predictive performance remains comparable to or improves upon that of the original optimizer in most cases. As shown in Figure~\ref{fig:regression}, incorporating the VFA algorithm into SGD and Adam accelerates the improvement in test $R^2$ compared with the corresponding original optimizers. This effect is particularly pronounced for small initial weight variance ($\sigma_0=0.01$) in SGD (Panel (e)). When the learning process starts from too small an initialization, it takes a long time to reach a stable learning process. However, we can accelerate the learning process and shorten this slow-learning phase using our algorithm. For Adam, the VFA algorithm also accelerates convergence toward high $R^2$ values, but the acceleration speed is not the same as SGD because the original Adam optimizer already exhibits rapid improvement during the early stages of training. 

\begin{figure}[!tbp]
\vspace{-0.5cm}
\centering

\begingroup

\setlength{\tabcolsep}{0pt}
\renewcommand{\arraystretch}{1.0}

\begin{tabular}{
    @{}
    >{\centering\arraybackslash}m{0.04\linewidth}
    @{\hspace{0.005\linewidth}}
    >{\centering\arraybackslash}m{0.315\linewidth}
    @{\hspace{0.005\linewidth}}
    >{\centering\arraybackslash}m{0.315\linewidth}
    @{\hspace{0.005\linewidth}}
    >{\centering\arraybackslash}m{0.315\linewidth}
    @{}
}


&
{He normal}
&
{$\sigma_0=0.01$}
&
{$\sigma_0=1.0$}

\\[6pt]


\rotatebox[origin=c]{90}{
    \textbf{DNN3}
}

&
\plotpanel{a}{
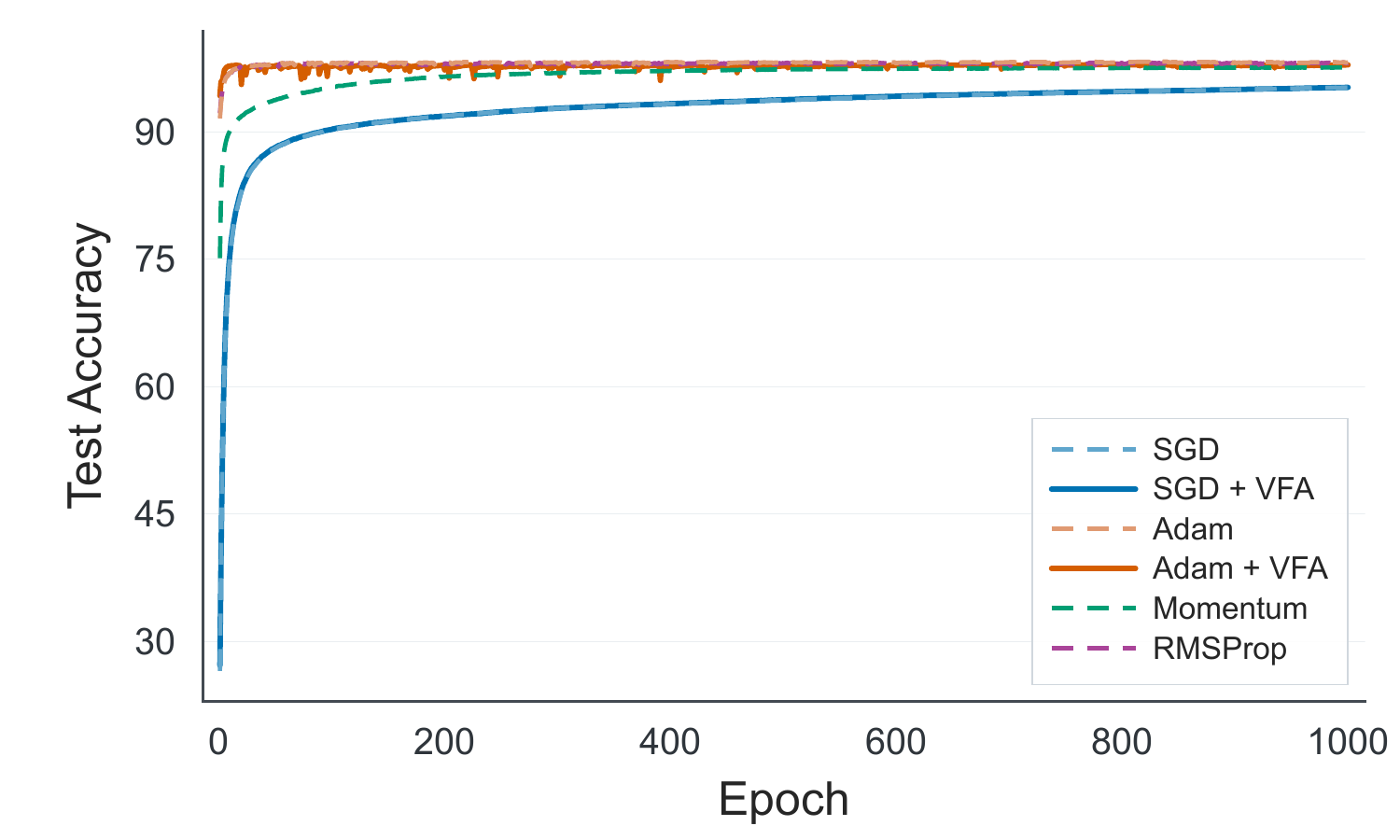
}

&
\plotpanel{b}{
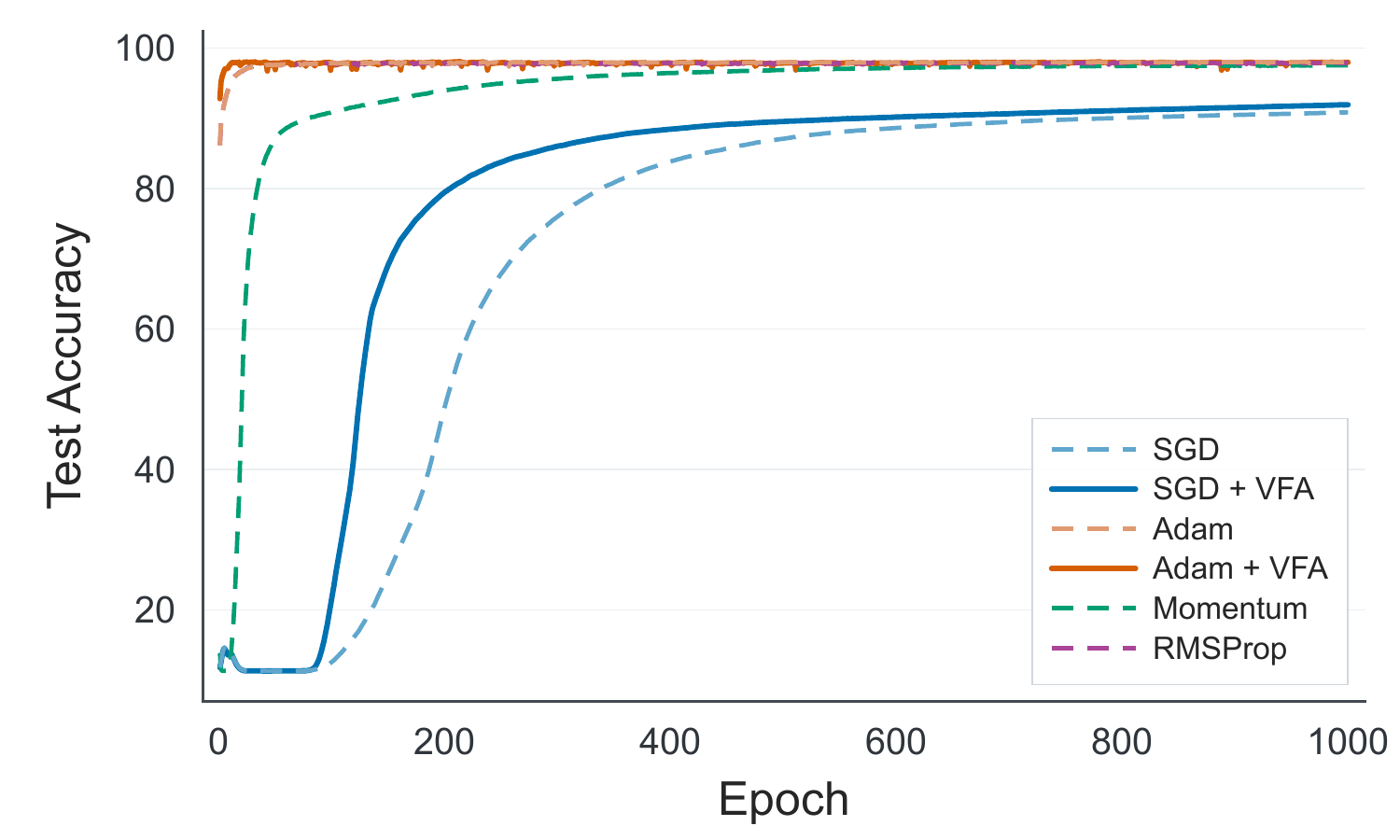
}

&
\plotpanel{c}{
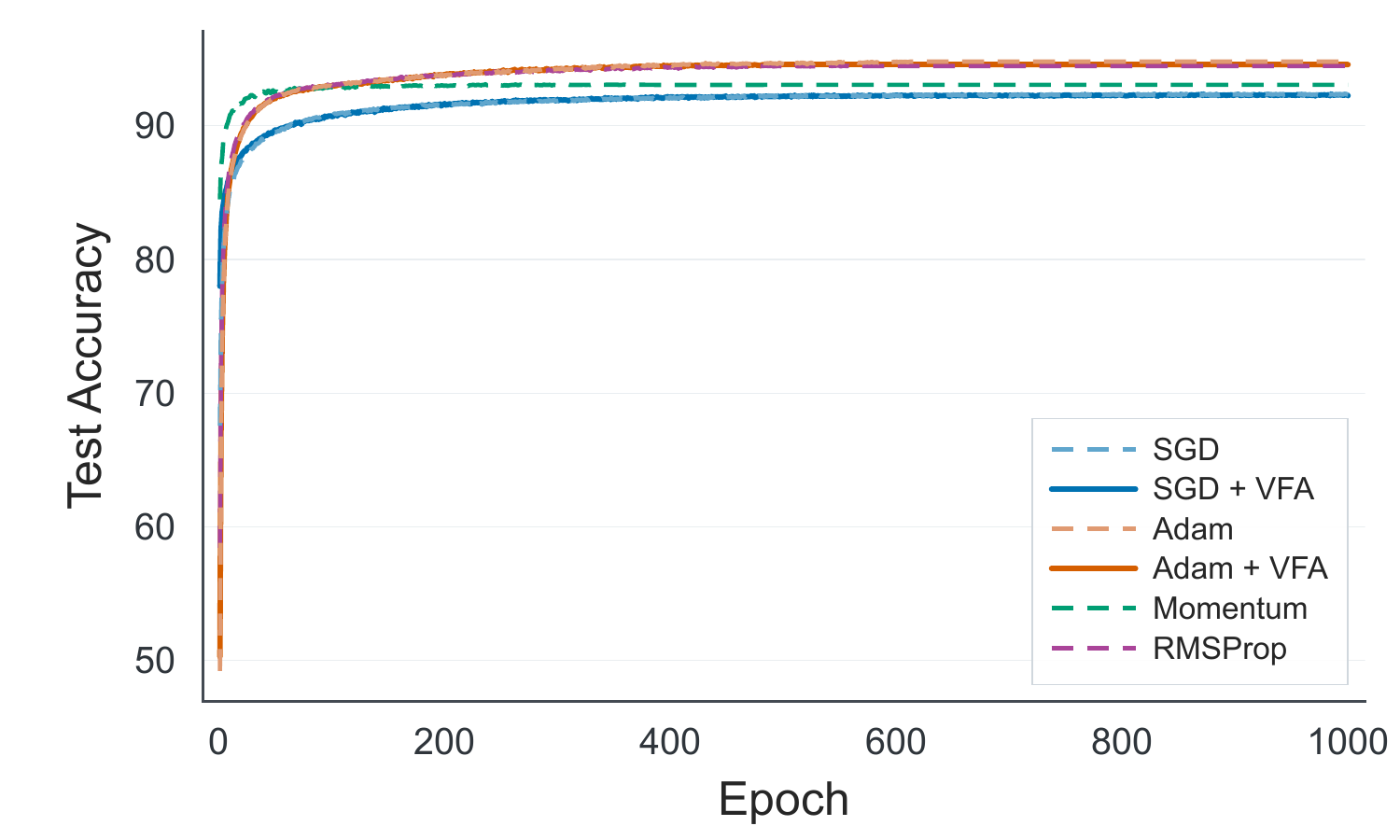
}

\\[10pt]


\rotatebox[origin=c]{90}{
    \textbf{CNN2}
}

&
\plotpanel{d}{
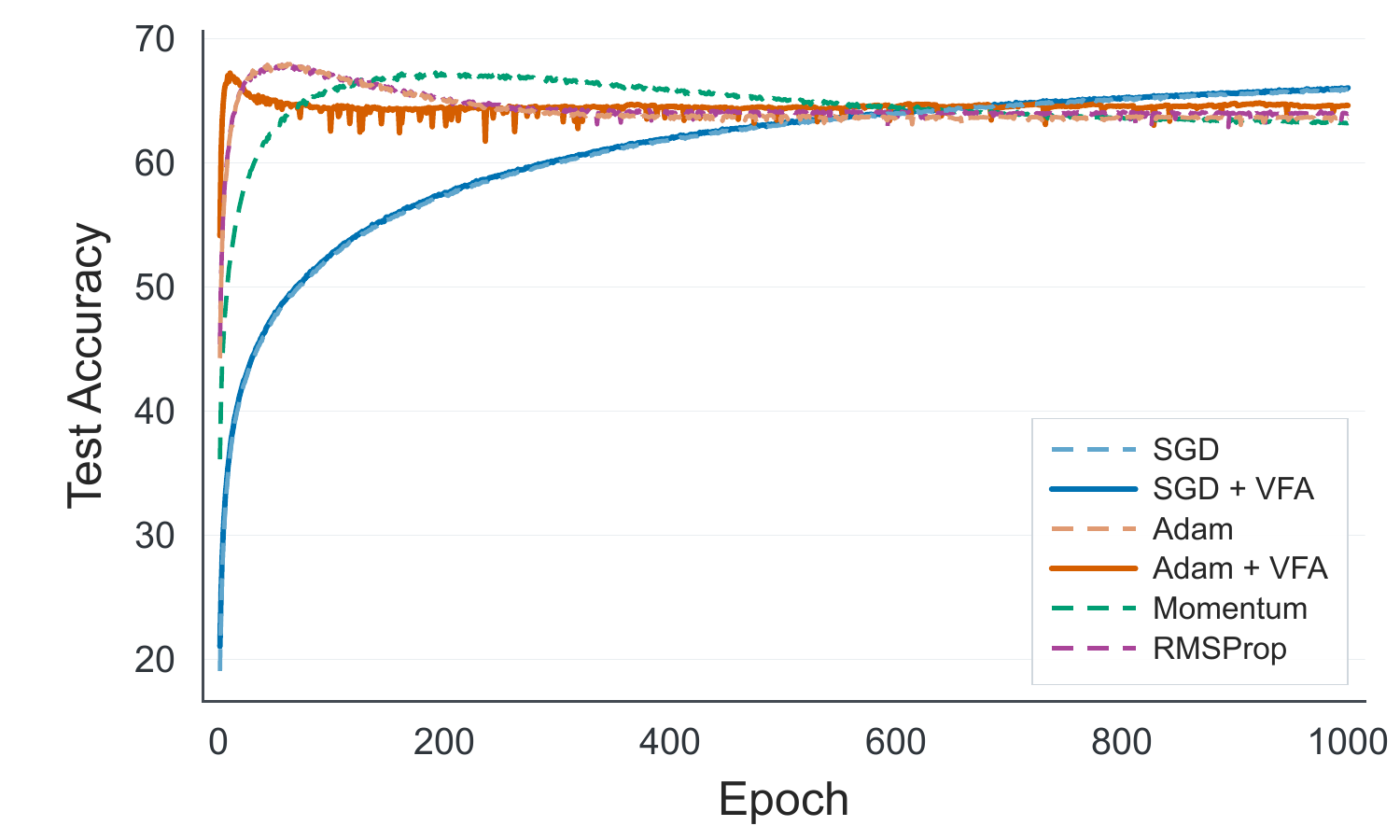
}

&
\plotpanel{e}{
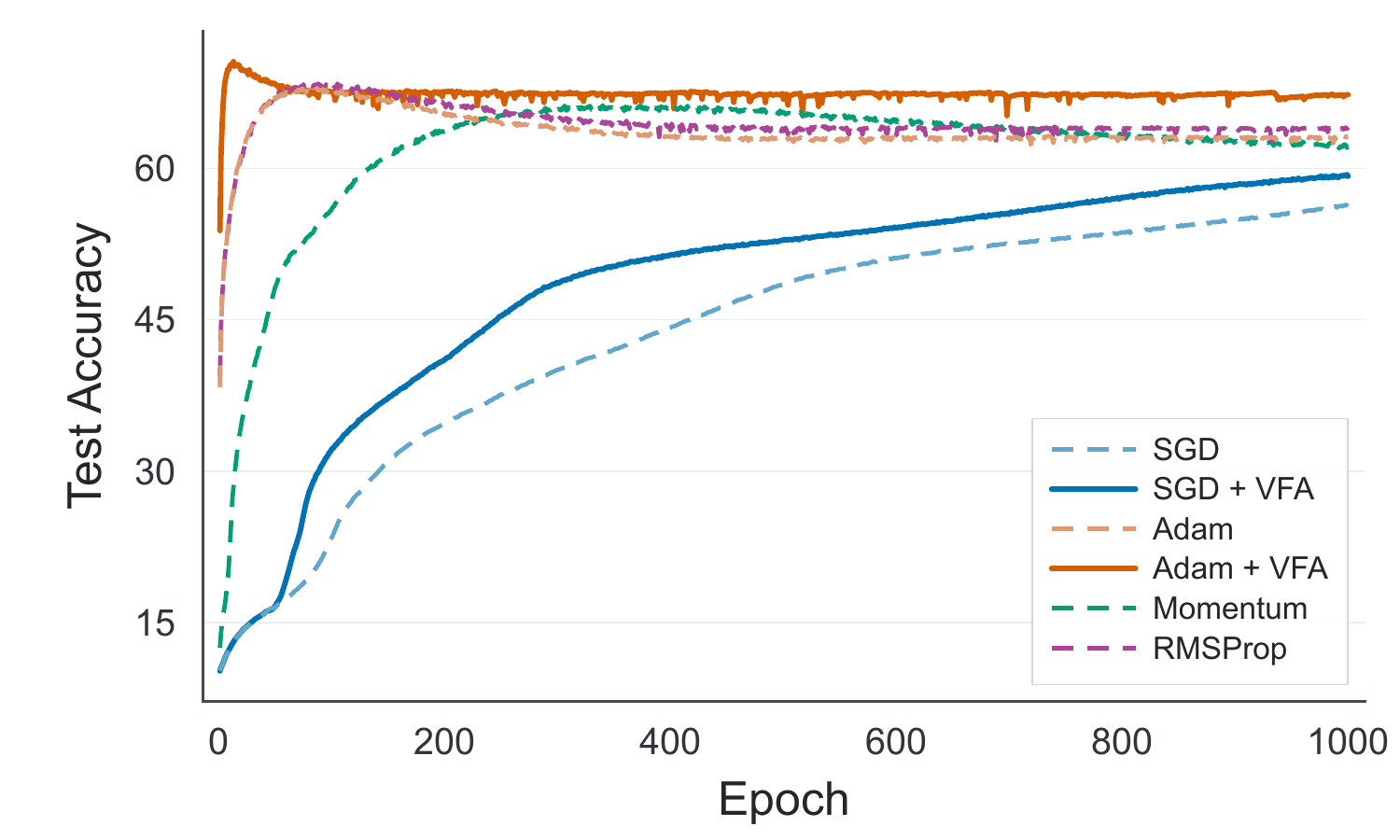
}

&
\plotpanel{f}{
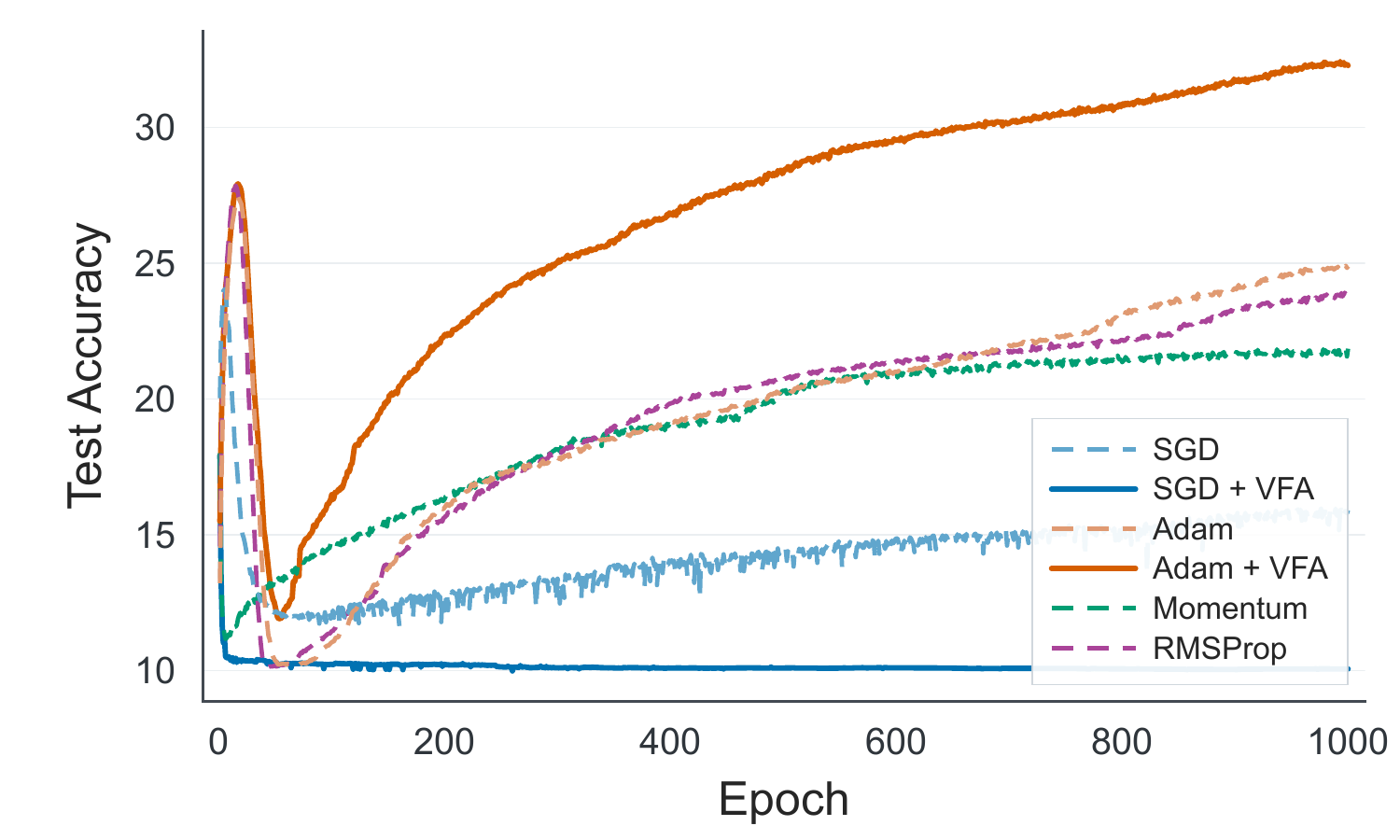
}

\\[10pt]


\rotatebox[origin=c]{90}{
    \textbf{VGG}
}

&
\plotpanel{g}{
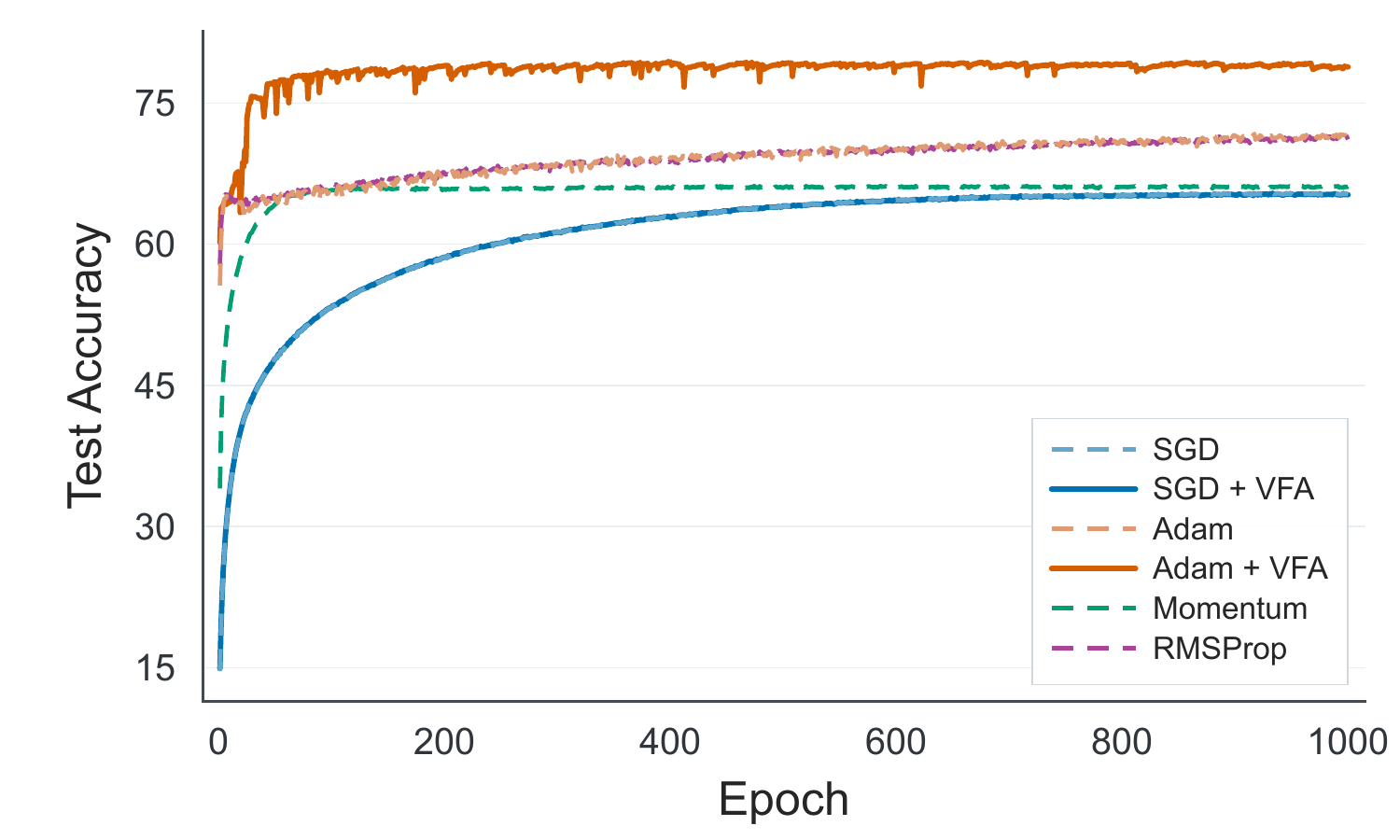
}

&
\plotpanel{h}{
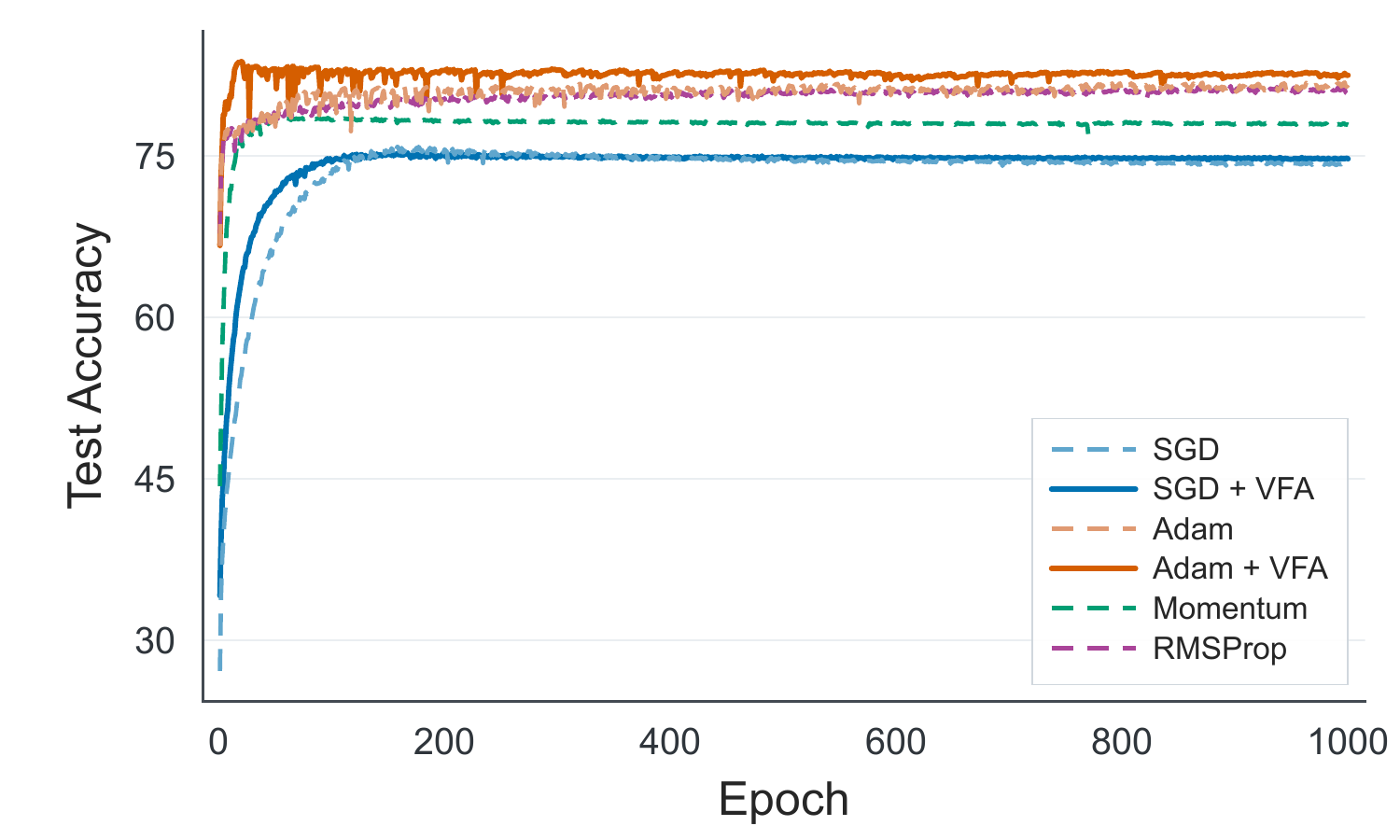
}

&
\plotpanel{i}{
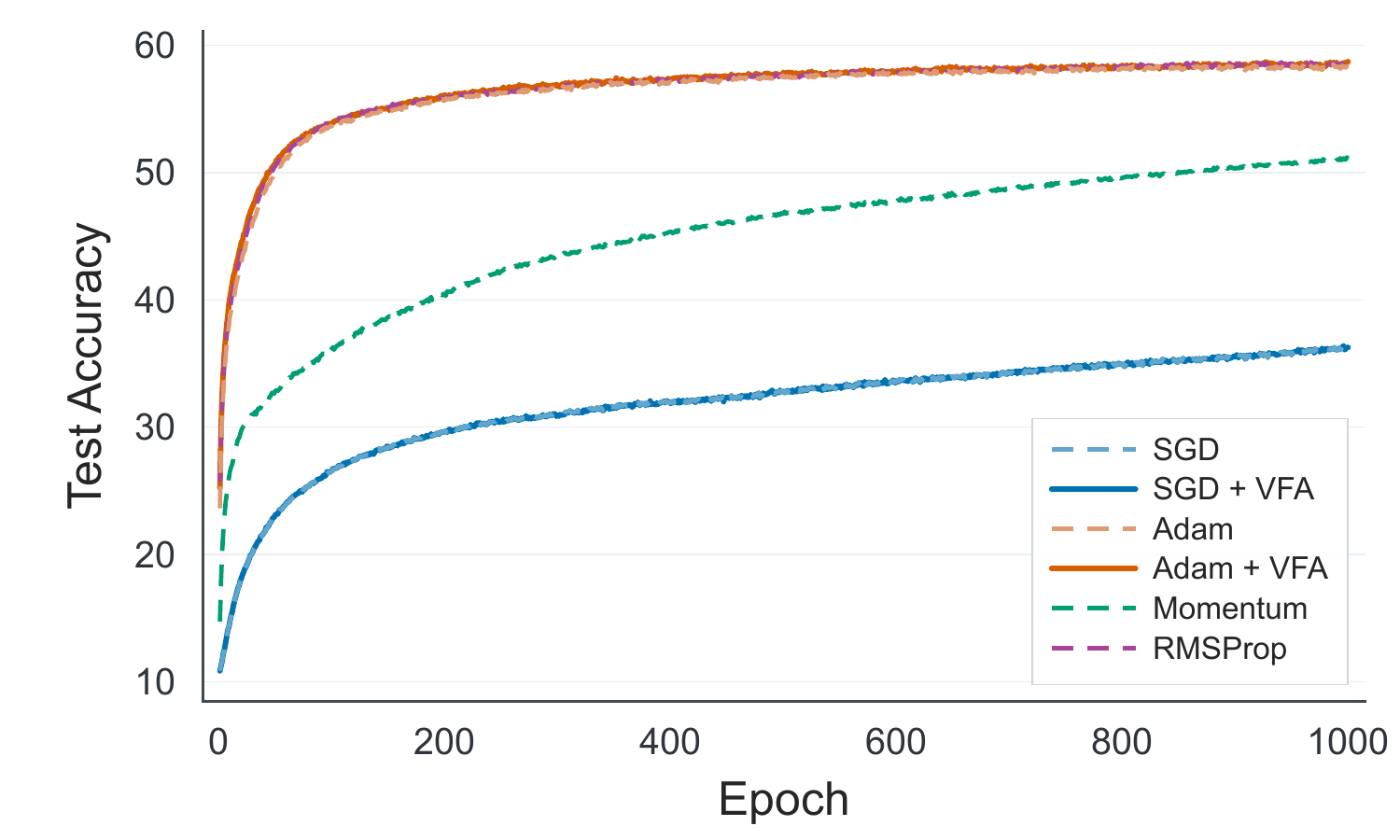
}

\end{tabular}

\endgroup

\caption{
\textbf{Classification performance under different
weight initialization conditions.}
Test accuracy trajectories for
(a-c) MNIST/DNN3,
(d-f) CIFAR-10/CNN2,
and (g-i) CIFAR-10/VGG.
The curves represent the mean over five training seeds.
Solid lines indicate SGD + VFA and Adam + VFA,
whereas dashed lines indicate conventional optimizers. Left panels show the result of He normal initialization, the center panels show the result of $\sigma_0=0.01$, and the right panels show the result of $\sigma=1.0$
}

\label{fig:classification}

\end{figure}
\subsection{Results of classification problems}
We next analyze the performance of our VFA algorithm on classification tasks using the MNIST and CIFAR-10 datasets. Figure~\ref{fig:classification} shows the evolution of test accuracy as a function of the training epoch. Panels (a-c) correspond to MNIST using a fully connected shallow three-layer neural network (DNN3), while panels (d-f) and (g-i) correspond to CIFAR-10 using two convolutional neural networks (CNN2 and VGG, respectively), under the same three weight initialization conditions as in the regression experiments. The results compare SGD and Adam with and without the VFA algorithm, together with conventional Momentum and RMSProp optimizers.

As shown in Figure~\ref{fig:classification}, when the initialization variance is small ($\sigma_0=0.01$), VFA accelerates SGD, particularly for DNN3 and CNN2, similarly to the regression experiments. Under this initialization, conventional SGD exhibits a long period of slow learning, whereas SGD with VFA shortens this phase and achieves higher test accuracy at earlier epochs. In contrast, when the initialization variance is large ($\sigma_0=1.0$), the effectiveness of VFA becomes less useful and depends strongly on the network architecture and the original optimizer. For example, in CNN2 (panel (f)), SGD with VFA exhibits lower test accuracy than conventional SGD, whereas Adam with VFA obtain higher accuracy than conventional Adam. One possible interpretation is that excessively large initial weights can lead to unfavorable optimization dynamics, for which simply accelerating the parameter updates does not necessarily improve predictive performance. Also, our theoretical perspective only works for SGD. Since VFA changes the learning rate according to the magnitude of temporal weight-variance variation without explicitly correcting the direction of optimization, accelerating such dynamics may not always lead to better results.

Moreover, under He normal initialization, the learning curves of conventional SGD and SGD with VFA are nearly identical for DNN3, CNN2, and VGG, as shown in panels (a), (d), and (g). In our previous work \cite{horii2026optimal}, we derived a theoretically optimal initialization variance under the locally quadratic and quasi-stationary SGD assumptions, whose dimension-dependent scaling is similar to that of He initialization. This theoretical observation is consistent with the present results, suggesting that He initialization may already provide an appropriate variance scale for SGD, resulting in a limited additional effect of variance-feedback acceleration. Interestingly, this behavior is not observed for Adam. In particular, for VGG under He normal initialization (panel (g)), incorporating VFA into Adam not only accelerates learning but also substantially improves the final test accuracy. At epoch 1000, the mean test accuracy increases from approximately 71.4\% for conventional Adam to 78.8\% for Adam with VFA, corresponding to an improvement of 7.4 percentage points averaged over five independent runs. This improvement suggests that variance-feedback acceleration may influence not only the learning speed but also the optimization trajectory. In a machine learning process, adaptive variation of the learning rate may change the learning trajectory and potentially guide optimization toward regions associated with better predictive performance. The results suggest that VFA may not only improve learning efficiency by accelerating the training process but also enhance final predictive performance, depending on the base optimizer and initialization conditions.

\begin{figure}[p]
\centering

\begingroup
\setlength{\tabcolsep}{0pt}
\renewcommand{\arraystretch}{1.0}

\begin{tabular}{
    @{}
    >{\centering\arraybackslash}m{0.065\linewidth}
    @{\hspace{0.012\linewidth}}
    >{\centering\arraybackslash}m{0.449\linewidth}
    @{\hspace{0.012\linewidth}}
    >{\centering\arraybackslash}m{0.449\linewidth}
    @{}
}


&
He normal
&
\textbf{$\sigma_0=0.01$}

\\[4pt]


\rotatebox[origin=c]{90}{\textbf{Abalone / SGD}}

&
\plotpanel{a}{
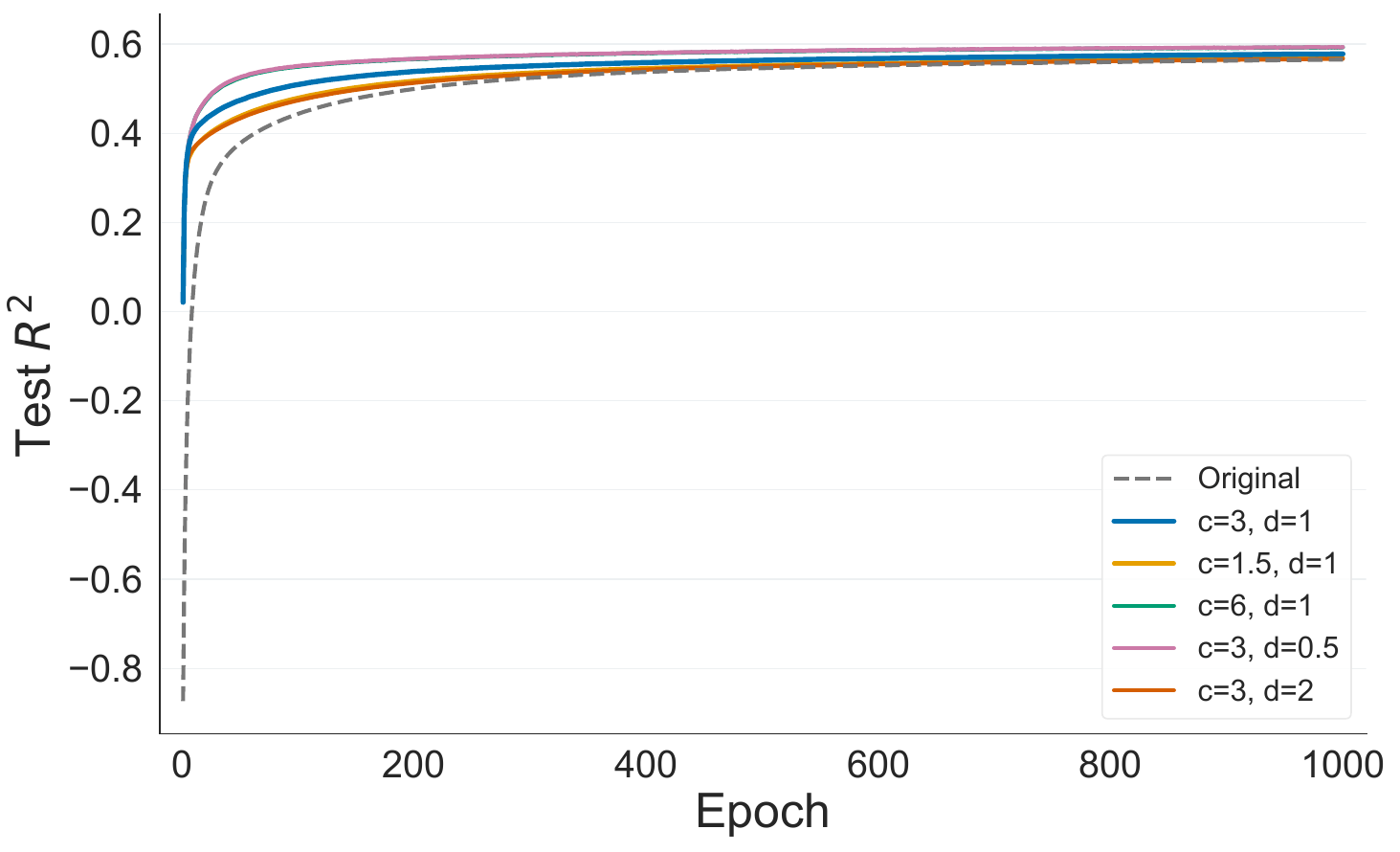
}

&
\plotpanel{b}{
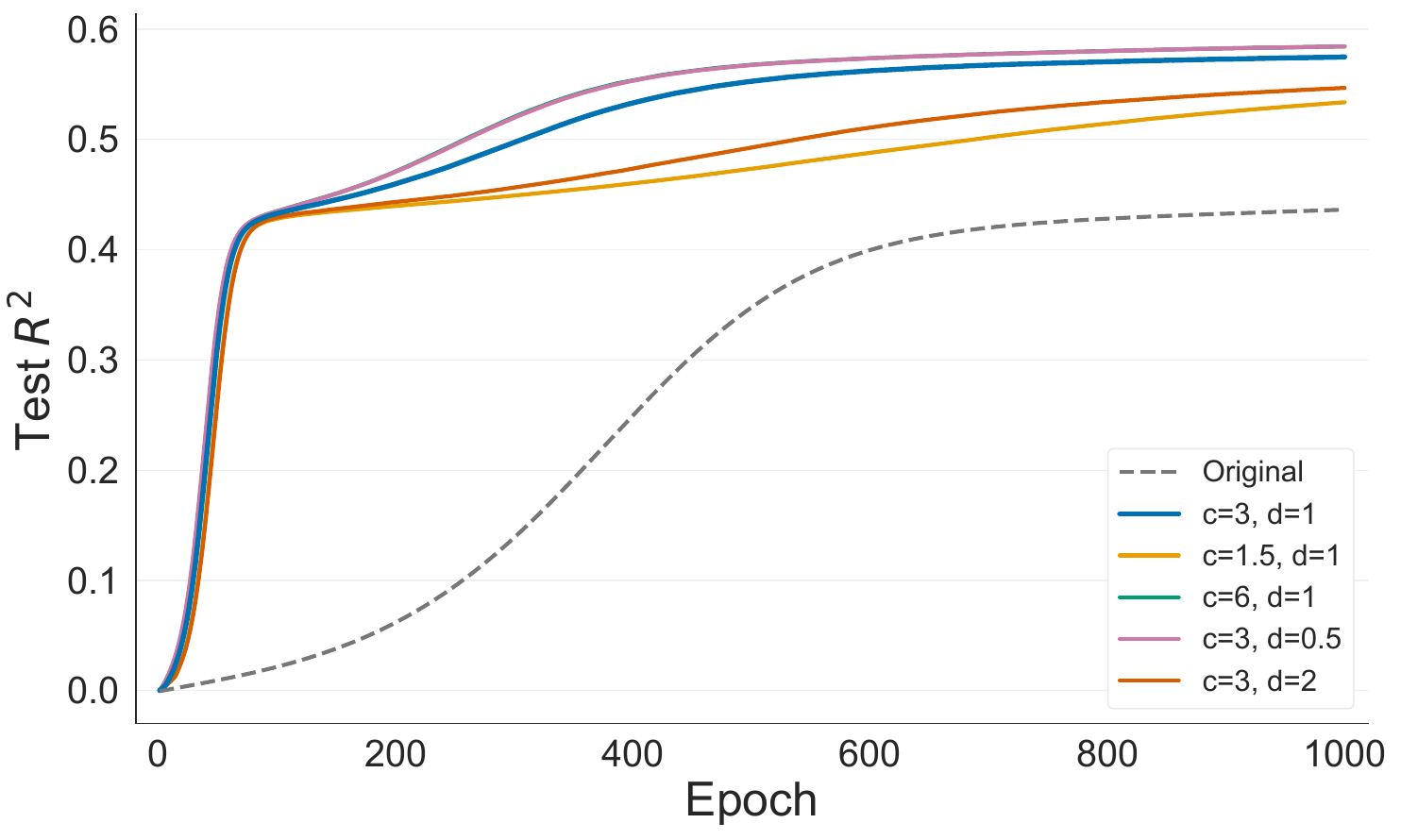
}

\\[6pt]


\rotatebox[origin=c]{90}{\textbf{Abalone / Adam}}

&
\plotpanel{c}{
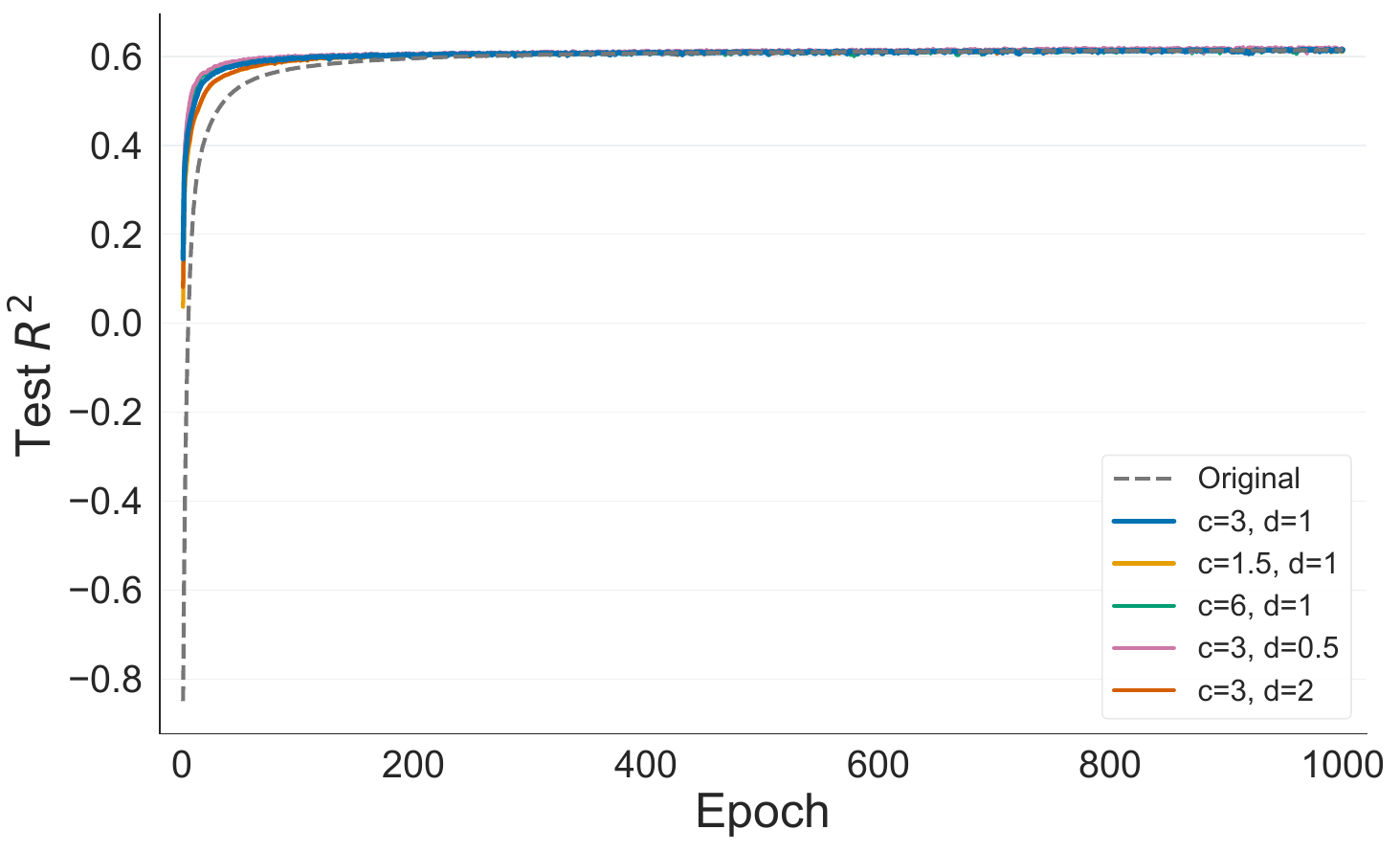
}

&
\plotpanel{d}{
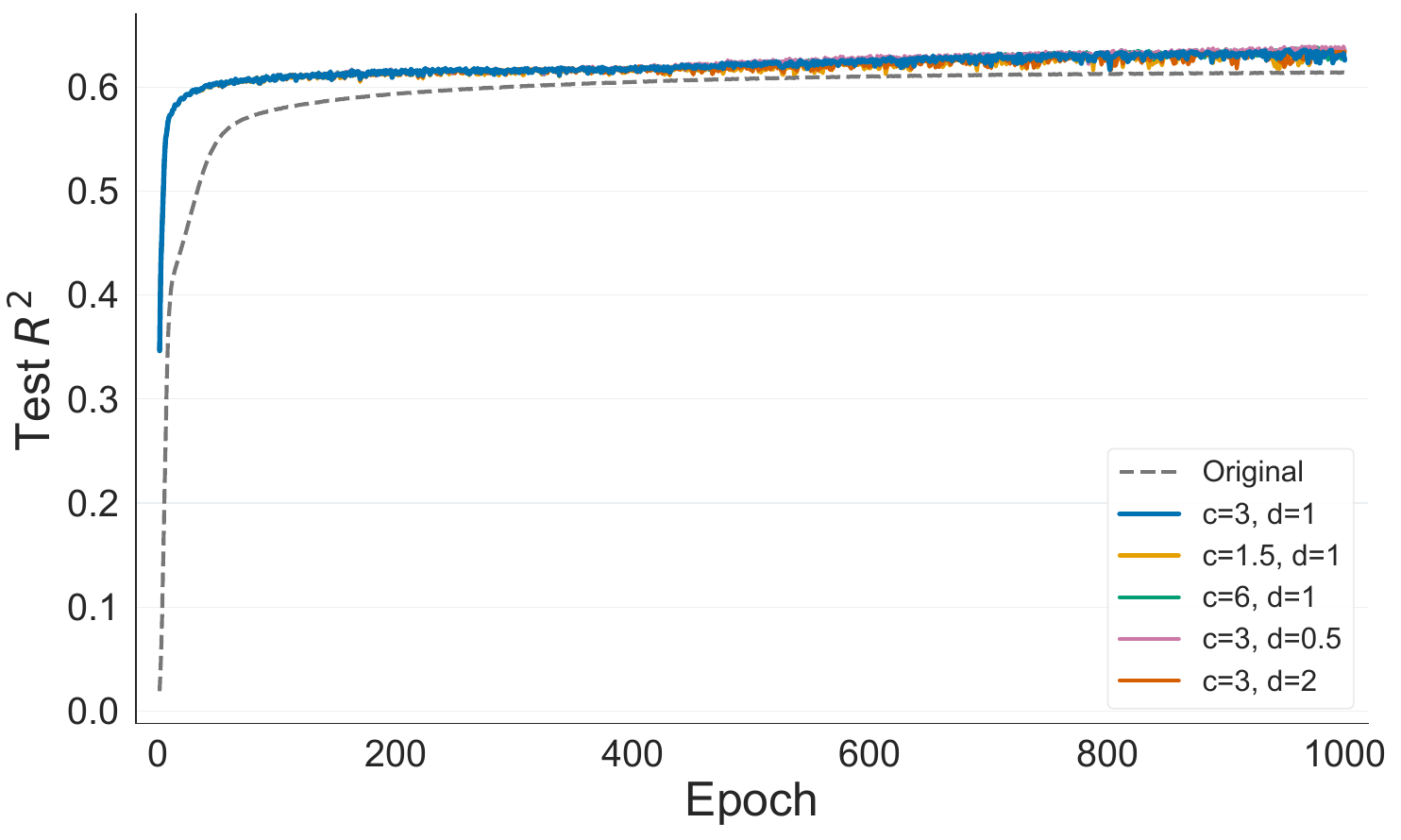
}

\\[12pt]


\rotatebox[origin=c]{90}{\textbf{VGG / SGD}}

&
\plotpanel{e}{
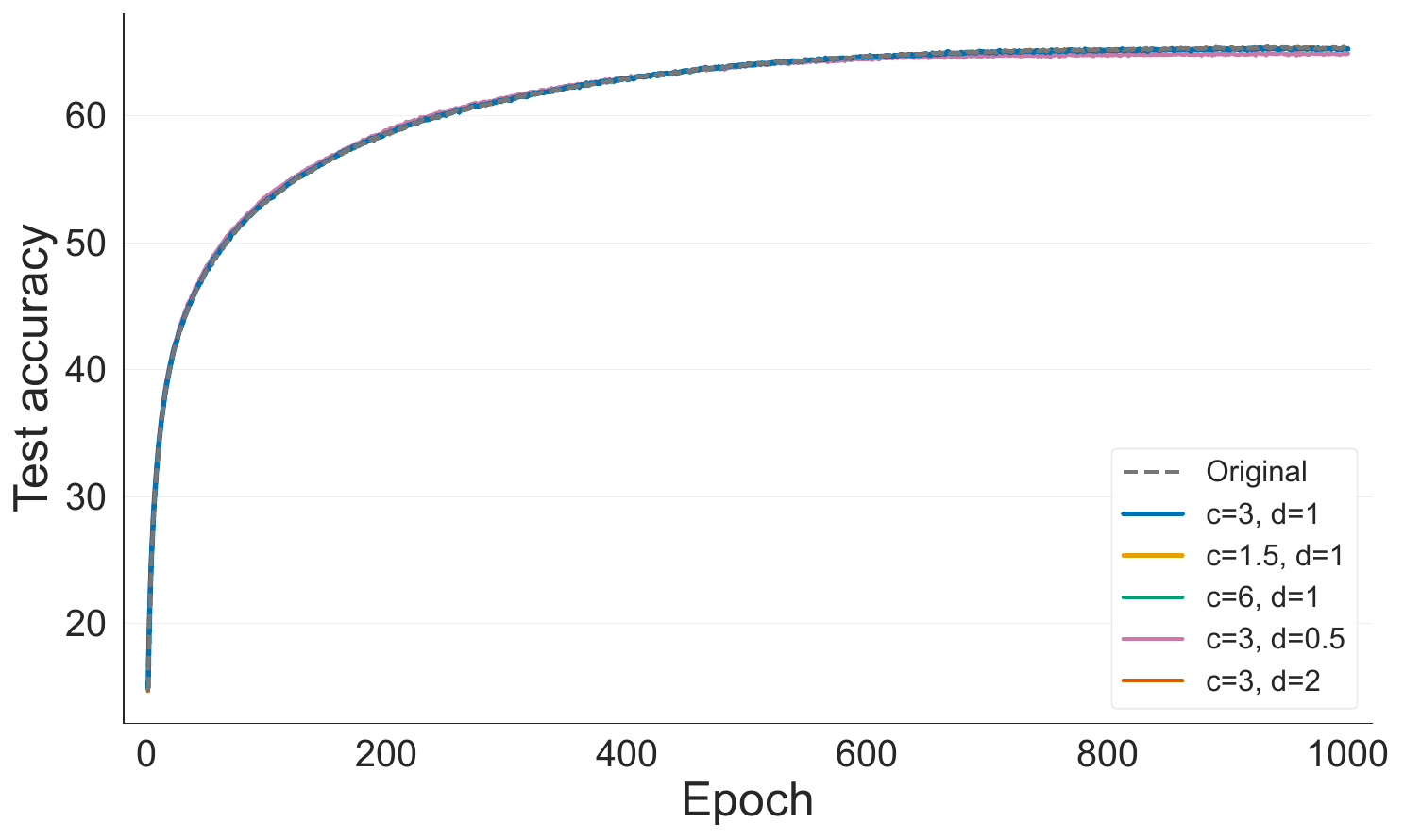
}

&
\plotpanel{f}{
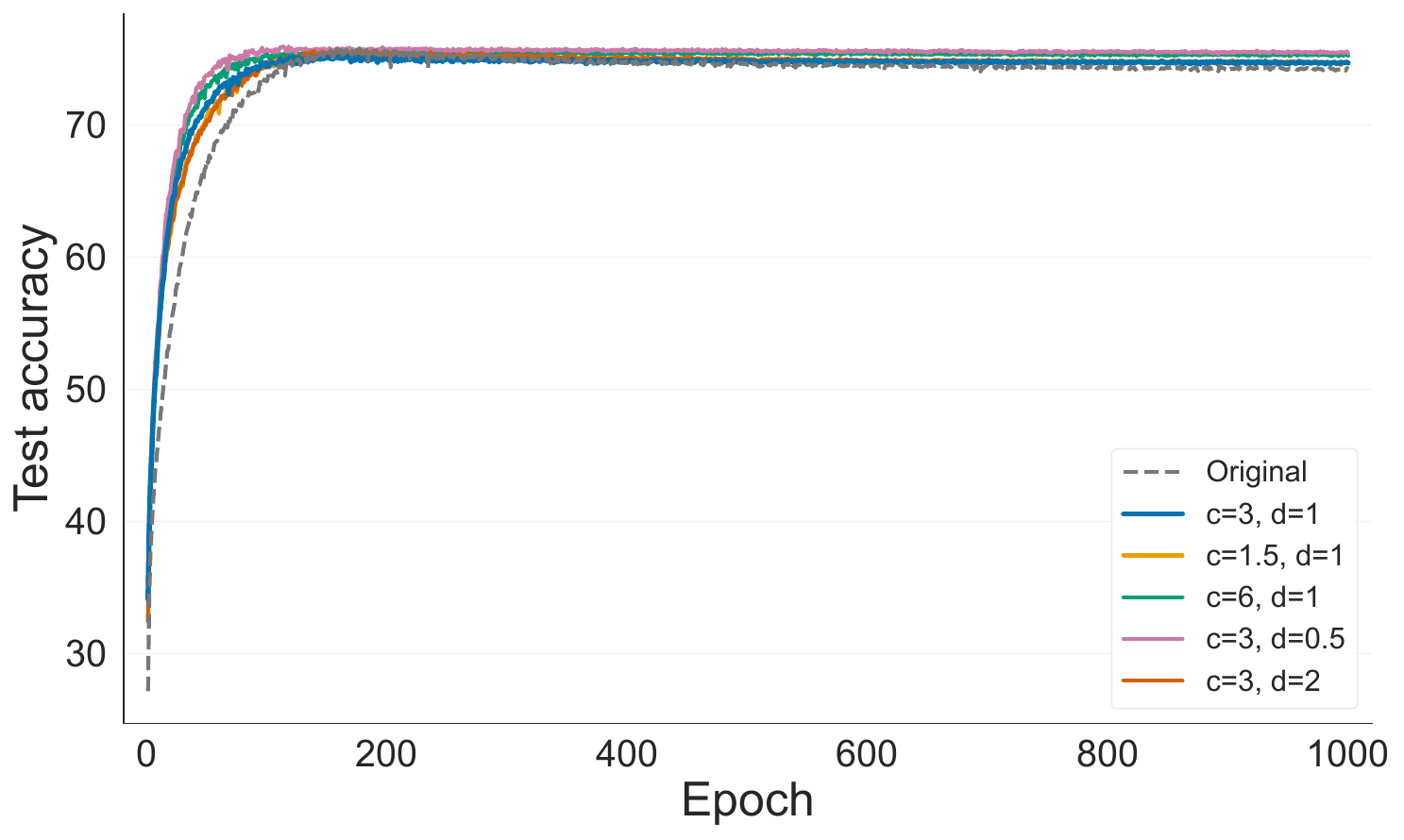
}

\\[6pt]


\rotatebox[origin=c]{90}{\textbf{VGG / Adam}}

&
\plotpanel{g}{
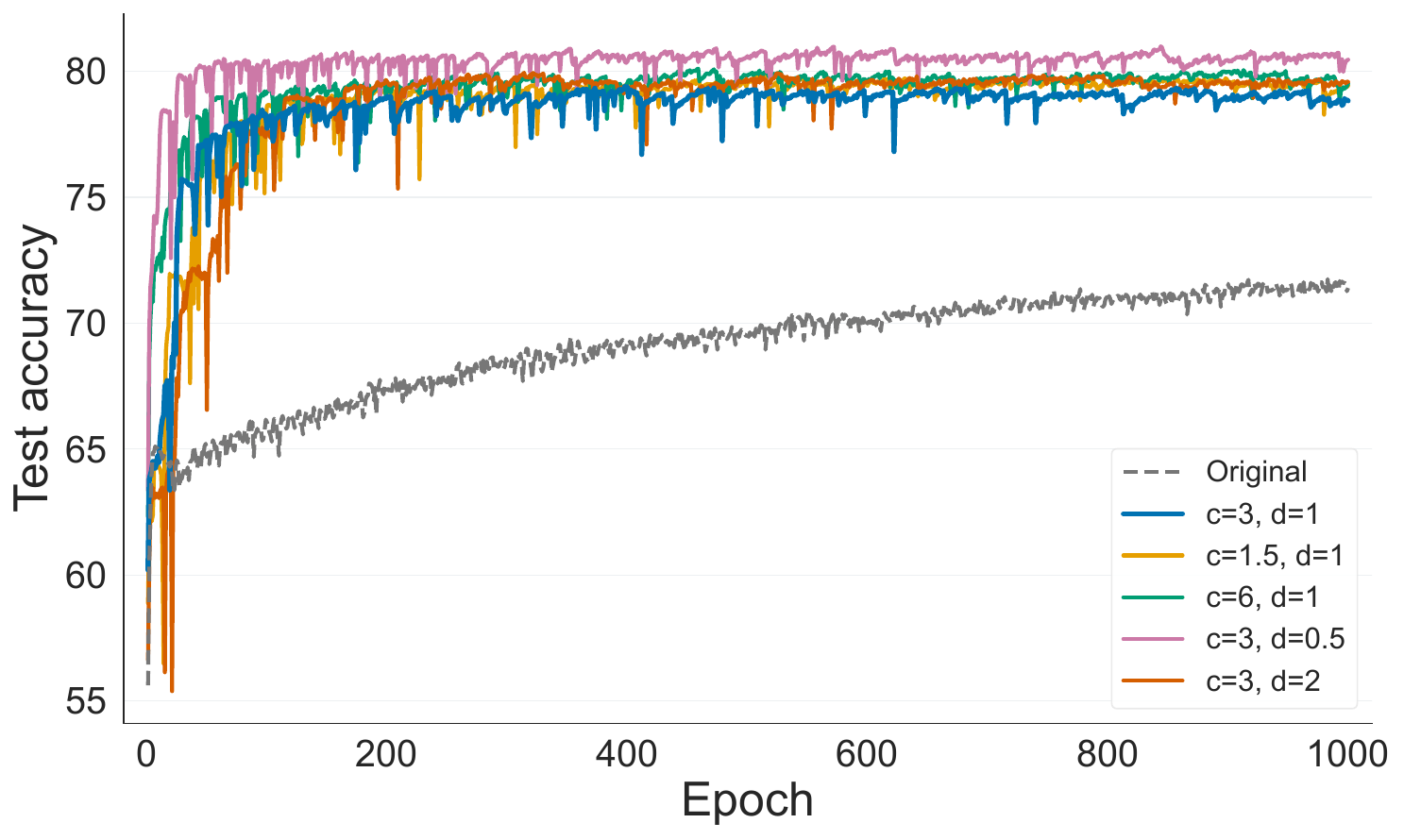
}

&
\plotpanel{h}{
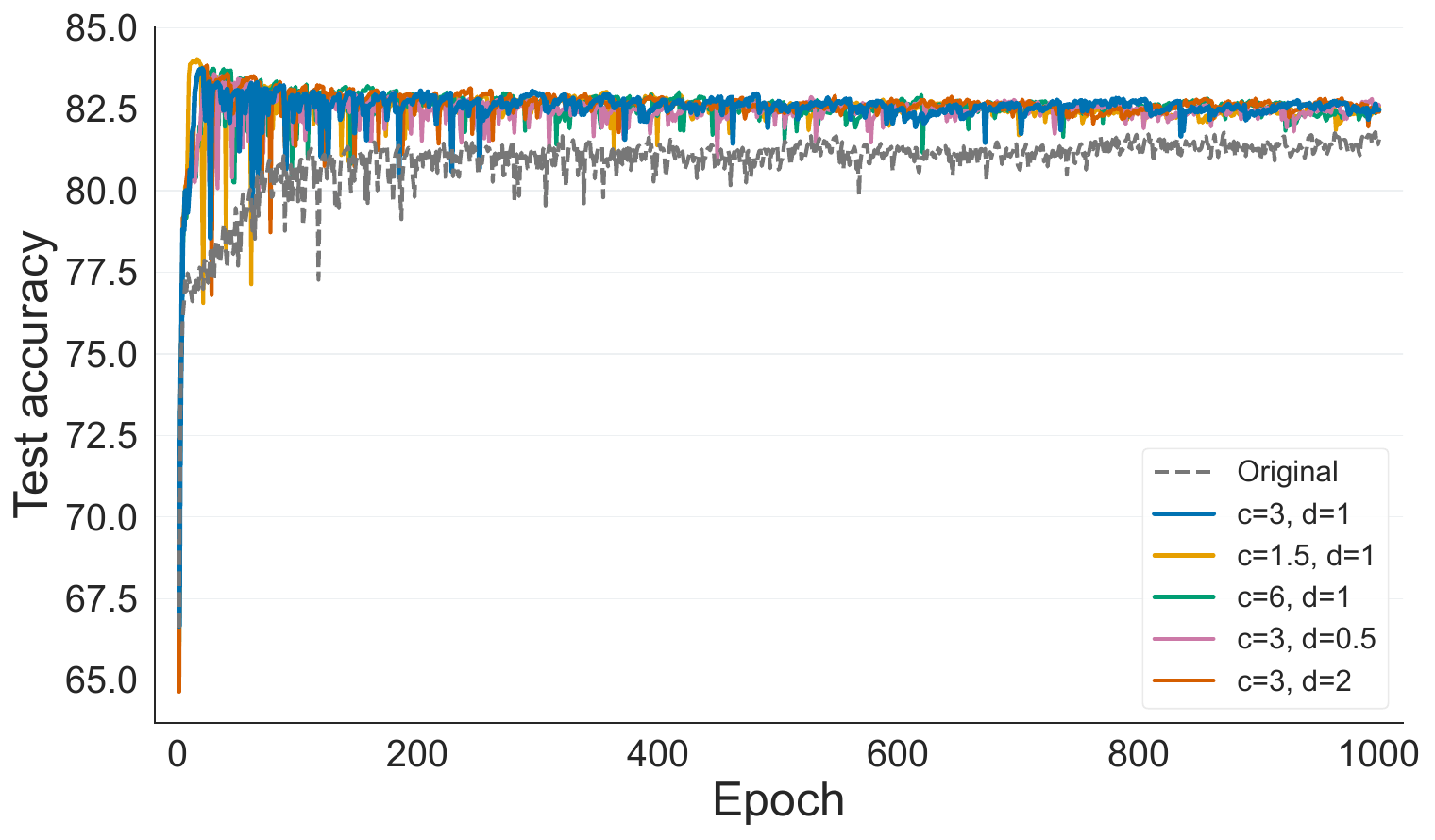
}

\end{tabular}

\endgroup

\caption{
\textbf{Sensitivity to the variance-acceleration parameters.}
Effects of the feedback parameters $c$ and $d$
on the test $R^2$ for Abalone (a-d)
and test accuracy for VGG on CIFAR-10 (e-h).
The curves represent the mean over five training seeds.
Gray dashed lines indicate the original optimizers
without VFA, while colored solid lines represent
VFA with different parameter settings. For hyperparameter, we vary $c\in\{1.5,3.0,6.0\}$ while fixing $d=1.0$, and $d\in\{0.5,1.0,2.0\}$ while fixing $c=3.0$.
}

\label{fig:cd_sensitivity}

\end{figure}
\subsection{Hyperparmeter sensitivity of $\exp(cR_{\ell,t}^{d})$ }
\label{sec:sensitivity}
In this section, we investigate the sensitivity of the VFA algorithm to the feedback parameters $c$ and $d$ in the acceleration factor $\exp(cR_{\ell,t}^{d})$ to evaluate its robustness. In the previous experiments, we used $c=3$, $d=1$, and the maximum scaling factor $r_{\rm max}=10$. Here, we examine whether the acceleration effect remains under different parameter settings, rather than being specific to a particular choice of $c$ and $d$. Specifically, we vary $c\in\{1.5,3.0,6.0\}$ while fixing $d=1.0$, and $d\in\{0.5,1.0,2.0\}$ while fixing $c=3.0$. Figure~\ref{fig:cd_sensitivity} shows the corresponding results for Abalone and VGG using SGD and Adam. The dashed curves represent the conventional optimizers, while the solid curves represent VFA with different feedback parameters. Overall, VFA accelerates learning and improves performance relative to the corresponding conventional optimizers in most settings. It indicates that the observed acceleration is not restricted to a single parameter choice. An exception is VGG with SGD under He normal initialization (panel (e)), where the learning curves remain nearly identical regardless of the feedback parameters.

In particular, the parameter setting $c=3$ and $d=0.5$ gives faster learning and higher test accuracy in several cases. This behavior can be understood from the dependence of the acceleration factor on $R_{\ell,t}$. For $0<R_{\ell,t}<1$, we have $\sqrt{R_{\ell,t}}>R_{\ell,t}$, and therefore, the learning-rate amplification can remain relatively strong even when the temporal change in weight variance becomes small. Nevertheless, as $R_{\ell,t}\to 0$, the acceleration factor approaches $\exp(cR_{\ell,t}^{d})\to 1$ for any $d>0$, and the effective learning rate returns to that of the original optimizer. This property allows VFA to reduce its influence as the weight variance stabilizes, while the upper bound $r_{\rm max}$ limits excessively large learning-rate amplification.

\subsection{Quantitative evaluation of learning acceleration}

To quantitatively assess the acceleration effect of VFA, we measure the ratio of the average number of epochs required by the original optimizer and its VFA-enhanced counterpart to reach a common performance threshold, defined as 95\% of the maximum validation performance achieved by the original optimizer. The acceleration ratio is defined as

\begin{equation}
S_{95\%}=\overline{T}_{95\%}^{\rm Original}/\overline{T}_{95\%}^{\rm VFA},
\end{equation}
where $\overline{T}_{95\%}^{\text{Original}}$ and $\overline{T}_{95\%}^{\text{VFA}}$ denote the average numbers of epochs required to reach this threshold, computed over five independent runs. We use the validation $R^2$ score for regression tasks and validation accuracy for classification tasks. A value of $S_{95\%}>1$ indicates that VFA accelerates convergence, with larger values corresponding to greater acceleration.


As shown in Table~\ref{tab:vfa_t95}, almost all VFA simulations reduce the number of epochs required to reach the target validation performance. In particular, for Abalone with SGD under $\sigma_0=0.01$ initialization, VFA achieves a 9.38 times acceleration. Similarly, for CNN2 with Adam under $\sigma_0=0.01$ initialization, the acceleration ratio reaches 10.24. Remarkably, for VGG with Adam under He normal initialization, VFA achieves an 11.35-times acceleration, whereas the acceleration ratio for SGD remains close to unity. These results indicate that the effectiveness of VFA depends on both the initialization conditions and the original optimizer. On the other hand, for CNN2 with SGD under $\sigma_0=1.0$ initialization, VFA does not reach the target accuracy within 1000 epochs, consistent with the stagnation observed in Figure~\ref{fig:classification}. In cases where the target-reaching epoch cannot be reliably evaluated across the five independent runs, the corresponding values are removed from Table~\ref{tab:vfa_t95}. In particular, almost all data are removed for regression problems with $\sigma_0=1.0$ because validation $R^2$ does not reach a positive value. In conclusion, our VFA algorithm can accelerate conventional SGD and the Adam optimizer, and the highest performance is for CIFAR-10 datasets on VGG under He initialization. 

\begin{table}[t]
\centering
\caption{Learning acceleration rate of the VFA algorithm across regression and classification tasks.}
\label{tab:vfa_t95}
\small
\setlength{\tabcolsep}{7pt}
\renewcommand{\arraystretch}{1.05}
\begin{tabular}{llcrrr}
\toprule
 & & & \multicolumn{2}{c}{$\overline{T}_{95\%}$ (epochs)} & \\
\cmidrule(lr){4-5}
Dataset & Init. & Optimizer & Original & +VFA & $S_{95\%}$ \\
\midrule
\multicolumn{6}{l}{\textit{Regression}} \\
Abalone & He & SGD & 404.6 & 199.6 & 2.03 \\
 & & Adam & 109.2 & 36.0 & 3.03 \\
 & $0.01$ & SGD & 684.4 & 73.0 & 9.38 \\
 & & Adam & 142.0 & 17.2 & 8.26 \\
 & $1.0$ & SGD & -- & -- & -- \\
 & & Adam & 946.4 & 824.8 & 1.15 \\
\addlinespace[3pt]
Auto MPG & He & SGD & 423.0 & 96.2 & 4.40 \\
 & & Adam & 262.0 & 78.8 & 3.32 \\
 & $0.01$ & SGD & 980.0 & 150.2 & 6.52 \\
 & & Adam & 173.4 & 18.2 & 9.53 \\
 & $1.0$ & SGD & -- & -- & -- \\
 & & Adam & -- & -- & -- \\
\midrule
\multicolumn{6}{l}{\textit{Classification}} \\
MNIST/DNN3 & He & SGD & 125.0 & 123.8 & 1.01 \\
 & & Adam & 2.8 & 1.2 & 2.33 \\
 & $0.01$ & SGD & 474.2 & 315.6 & 1.50 \\
 & & Adam & 7.8 & 2.0 & 3.90 \\
 & $1.0$ & SGD & 25.4 & 23.0 & 1.10 \\
 & & Adam & 26.2 & 26.8 & 0.98 \\
\addlinespace[3pt]
CIFAR-10/CNN2 & He & SGD & 459.8 & 454.0 & 1.01 \\
 & & Adam & 15.8 & 4.4 & 3.59 \\
 & $0.01$ & SGD & 800.0 & 565.0 & 1.42 \\
 & & Adam & 34.8 & 3.4 & 10.24 \\
 & $1.0$ & SGD & 122.2 & -- & -- \\
 & & Adam & 13.6 & 10.0 & 1.36 \\
\addlinespace[3pt]
CIFAR-10/VGG & He & SGD & 349.8 & 347.2 & 1.01 \\
 & & Adam & 236.0 & 20.8 & 11.35 \\
 & $0.01$ & SGD & 82.8 & 60.0 & 1.38 \\
 & & Adam & 16.8 & 4.4 & 3.82 \\
 & $1.0$ & SGD & 712.4 & 709.6 & 1.00 \\
 & & Adam & 187.2 & 171.8 & 1.09 \\
\bottomrule
\end{tabular}
\vspace{3pt}
\parbox{\linewidth}{\footnotesize
Values are averaged over five independent runs. No values indicate that the corresponding statistic could not be reliably estimated under the specified target criterion within 1000 epochs.
}
\end{table}

\subsection{Time evolution of weight variance}

In this section, we study the time evolution of weight variance during the learning process. In our previous work \cite{horii2026optimal}, we theoretically studied the quasi-stationary state of SGD under the locally quadratic loss approximation and the small learning rate regime. This theoretical perspective closely relates to the motivation behind our VFA algorithm, as time evolution of weight variance may reflect the learning dynamics relaxing toward a quasi-stationary state under appropriate assumptions. In the following simulations, we use the feedback parameters $c=3$ and $d=1$.

\begin{figure}[p]
\centering

\begingroup
\setlength{\tabcolsep}{0pt}
\renewcommand{\arraystretch}{1.0}

\begin{tabular}{
    @{}
    >{\centering\arraybackslash}m{0.065\linewidth}
    @{\hspace{0.012\linewidth}}
    >{\centering\arraybackslash}m{0.449\linewidth}
    @{\hspace{0.012\linewidth}}
    >{\centering\arraybackslash}m{0.449\linewidth}
    @{}
}


&
\textbf{Original}
&
\textbf{+ VFA}

\\[4pt]


\rotatebox[origin=c]{90}{\textbf{Abalone / SGD}}

&
\plotpanel{a}{
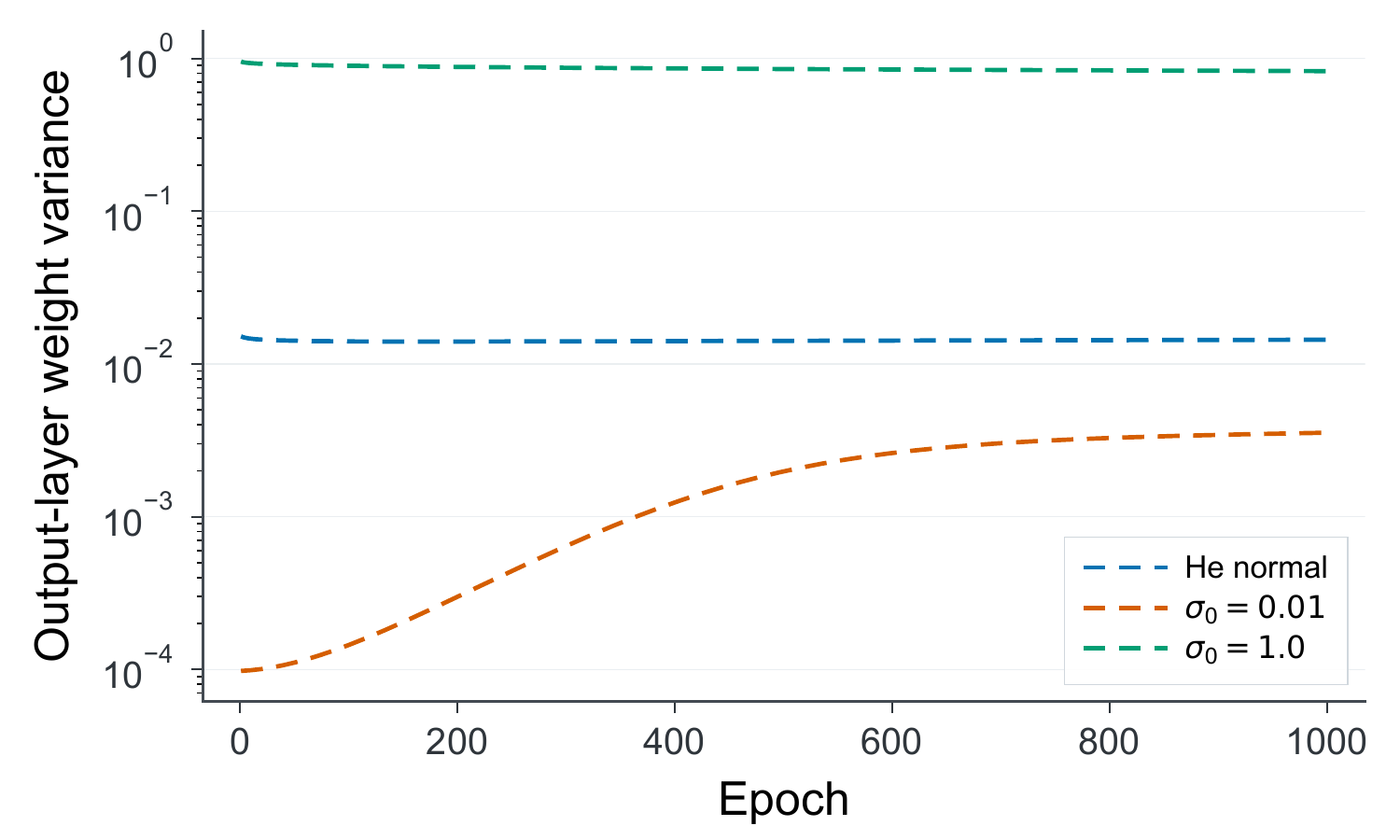
}

&
\plotpanel{b}{
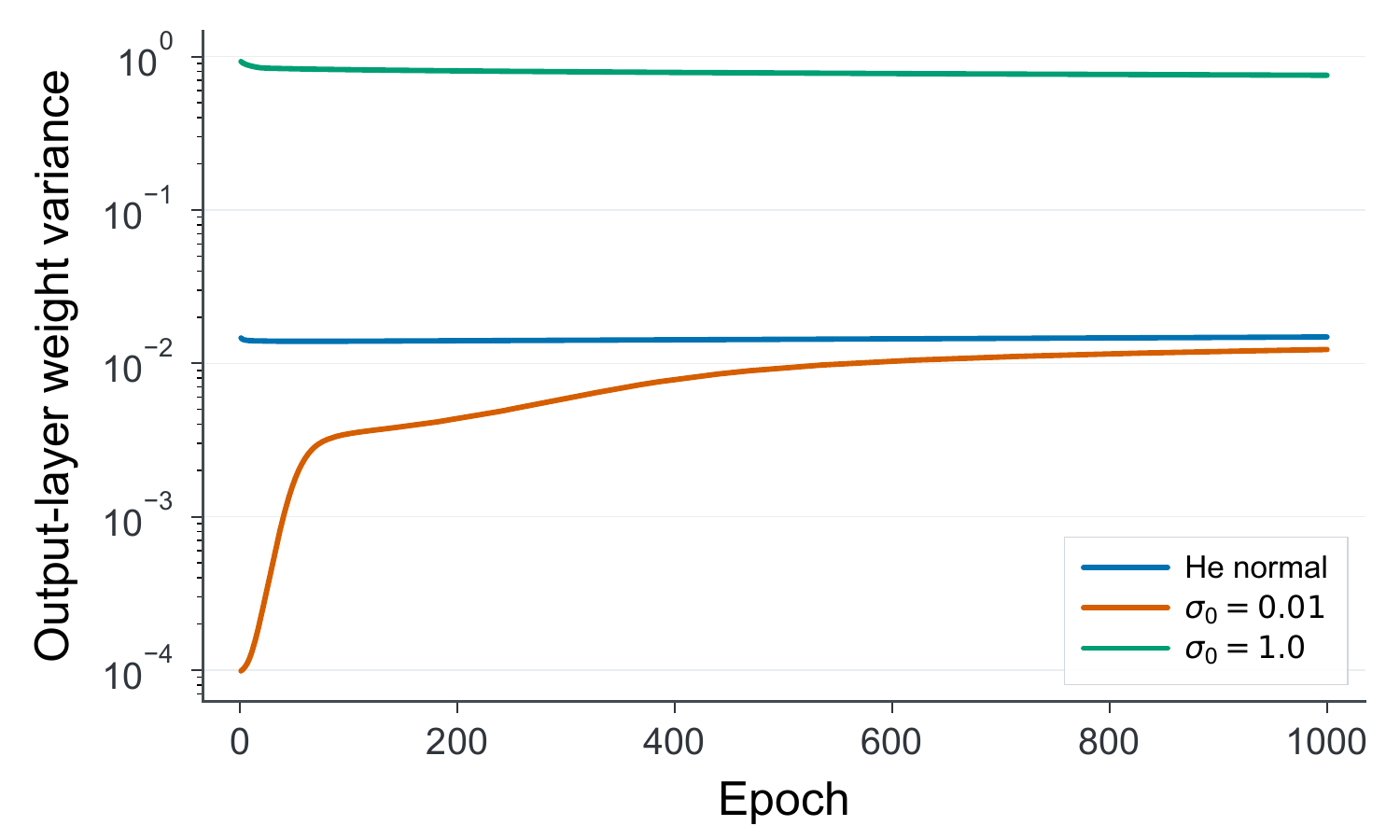
}

\\[6pt]


\rotatebox[origin=c]{90}{\textbf{Abalone / Adam}}

&
\plotpanel{c}{
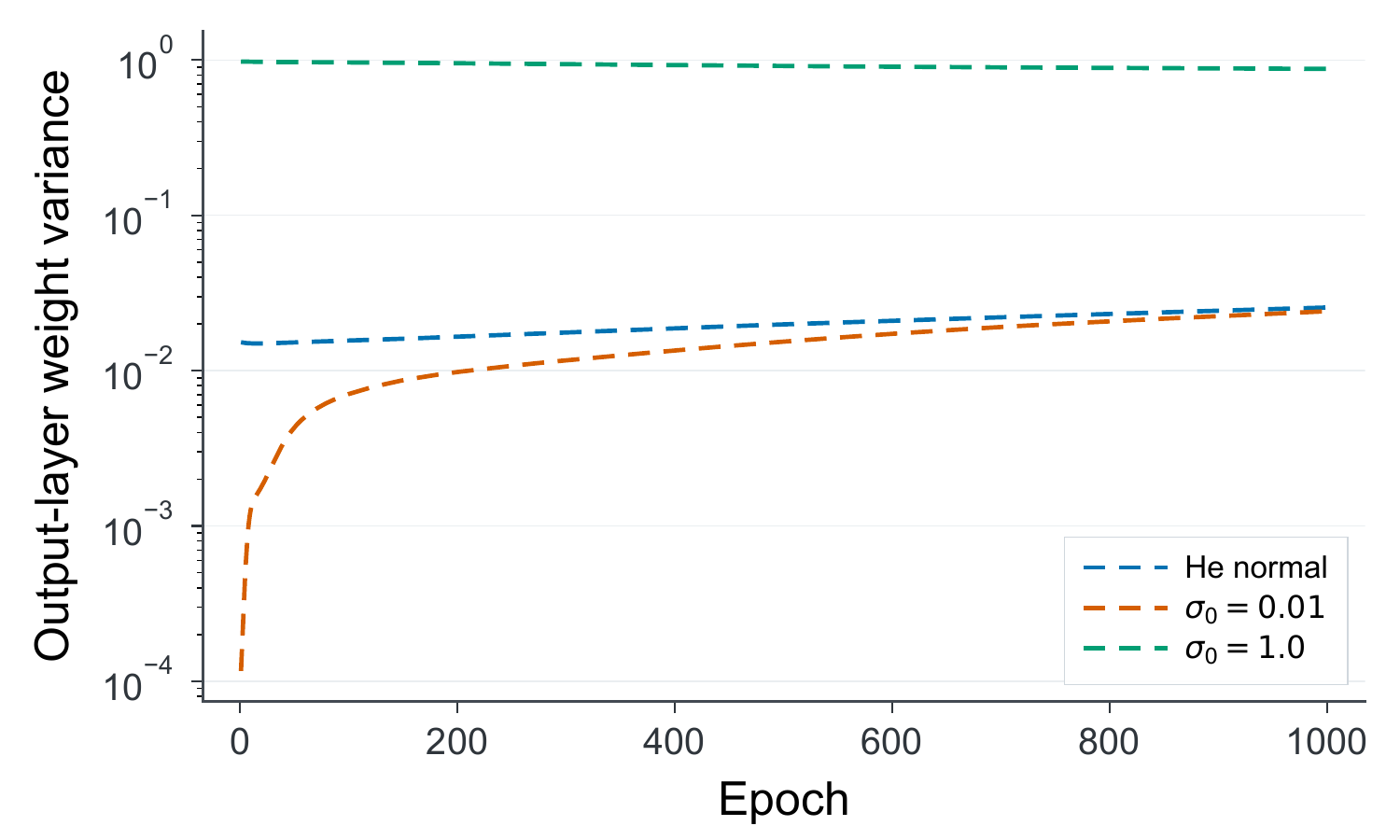
}

&
\plotpanel{d}{
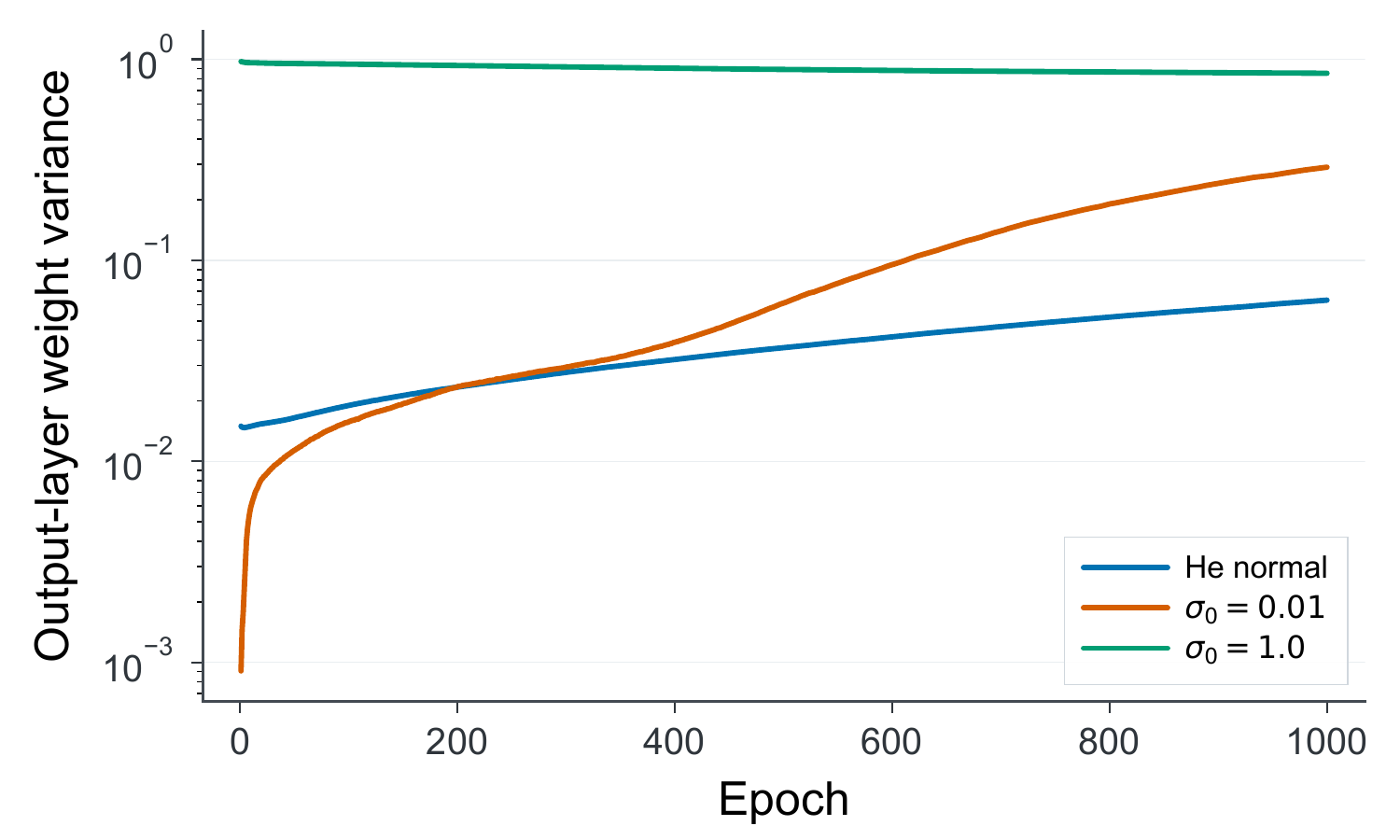
}

\\[12pt]


\rotatebox[origin=c]{90}{\textbf{VGG / SGD}}

&
\plotpanel{e}{
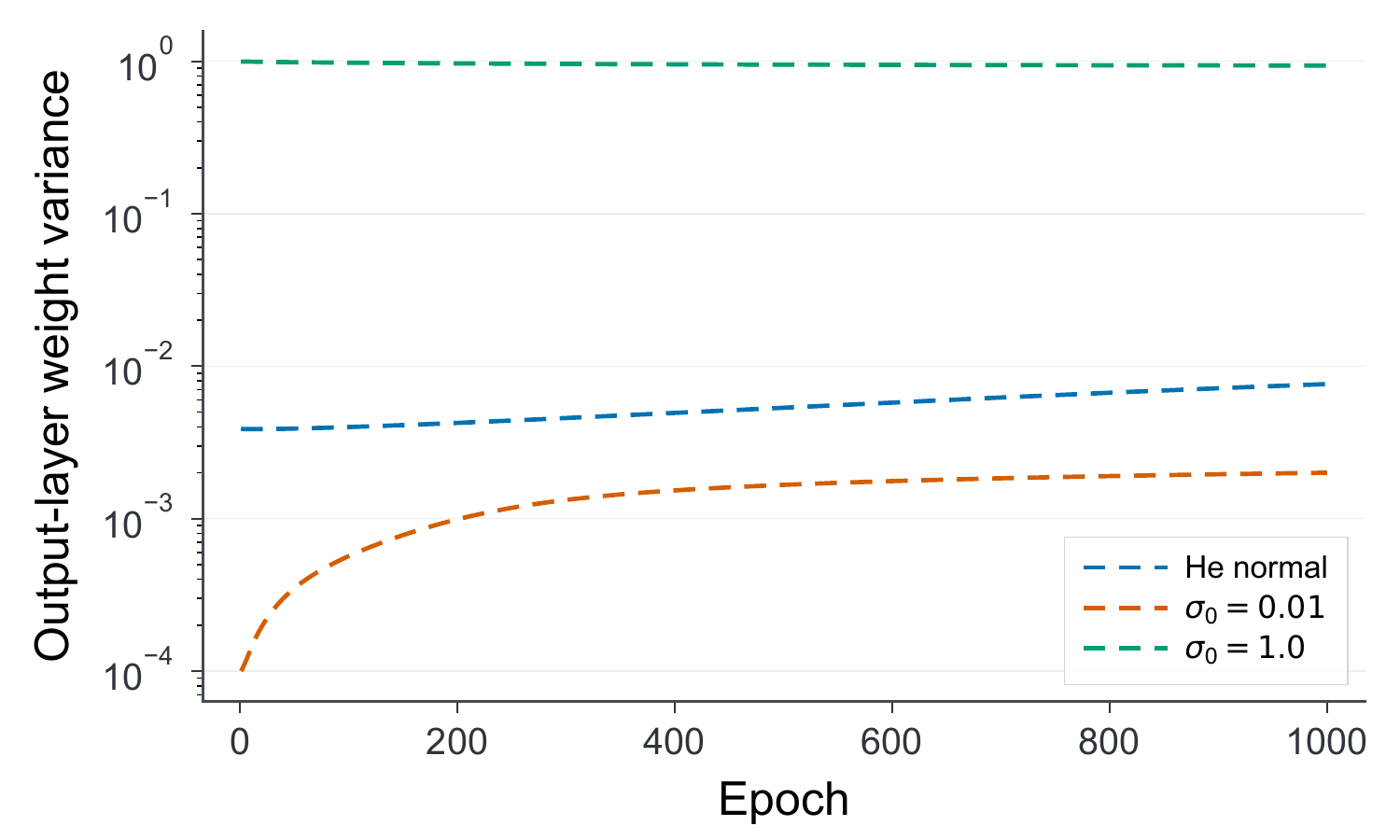
}

&
\plotpanel{f}{
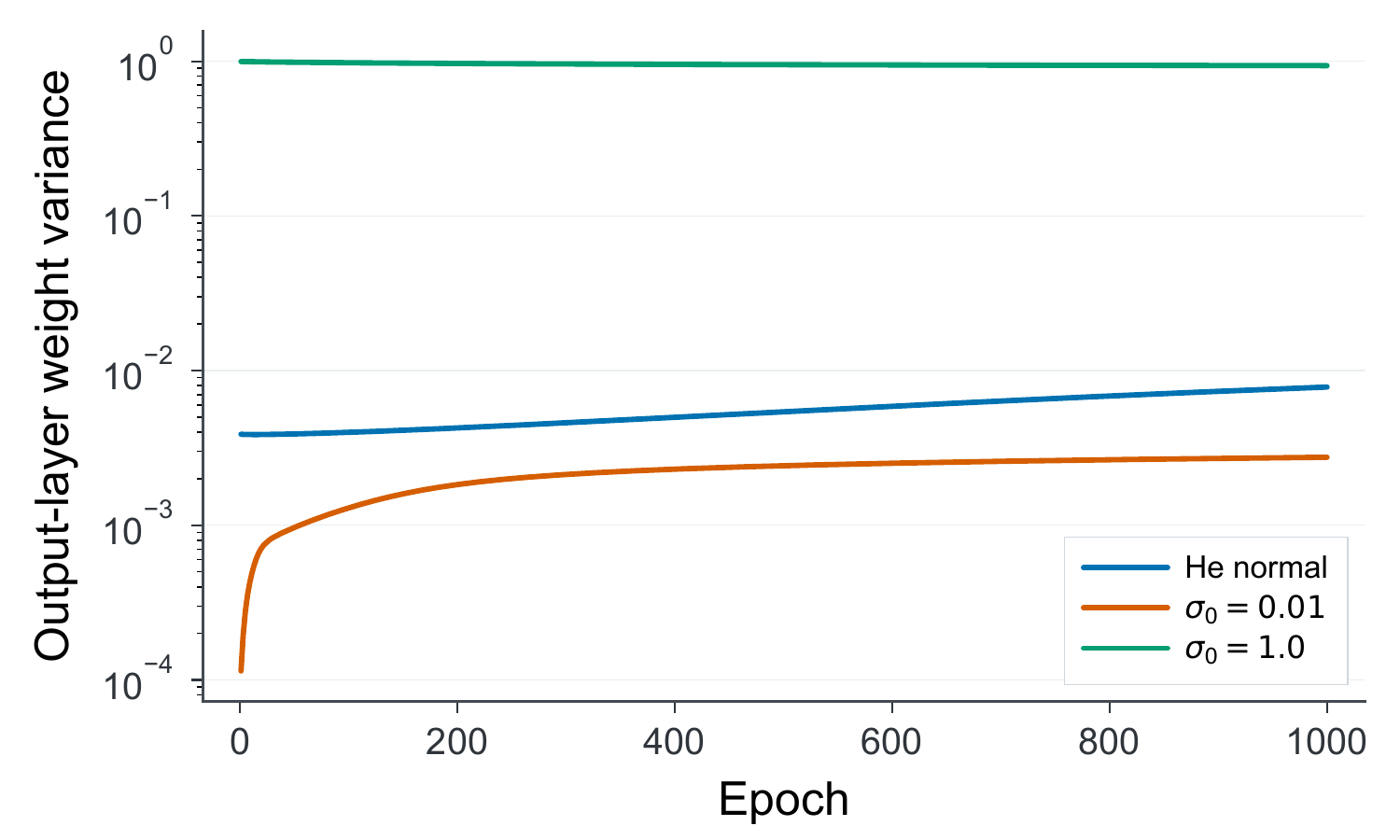
}

\\[6pt]


\rotatebox[origin=c]{90}{\textbf{VGG / Adam}}

&
\plotpanel{g}{
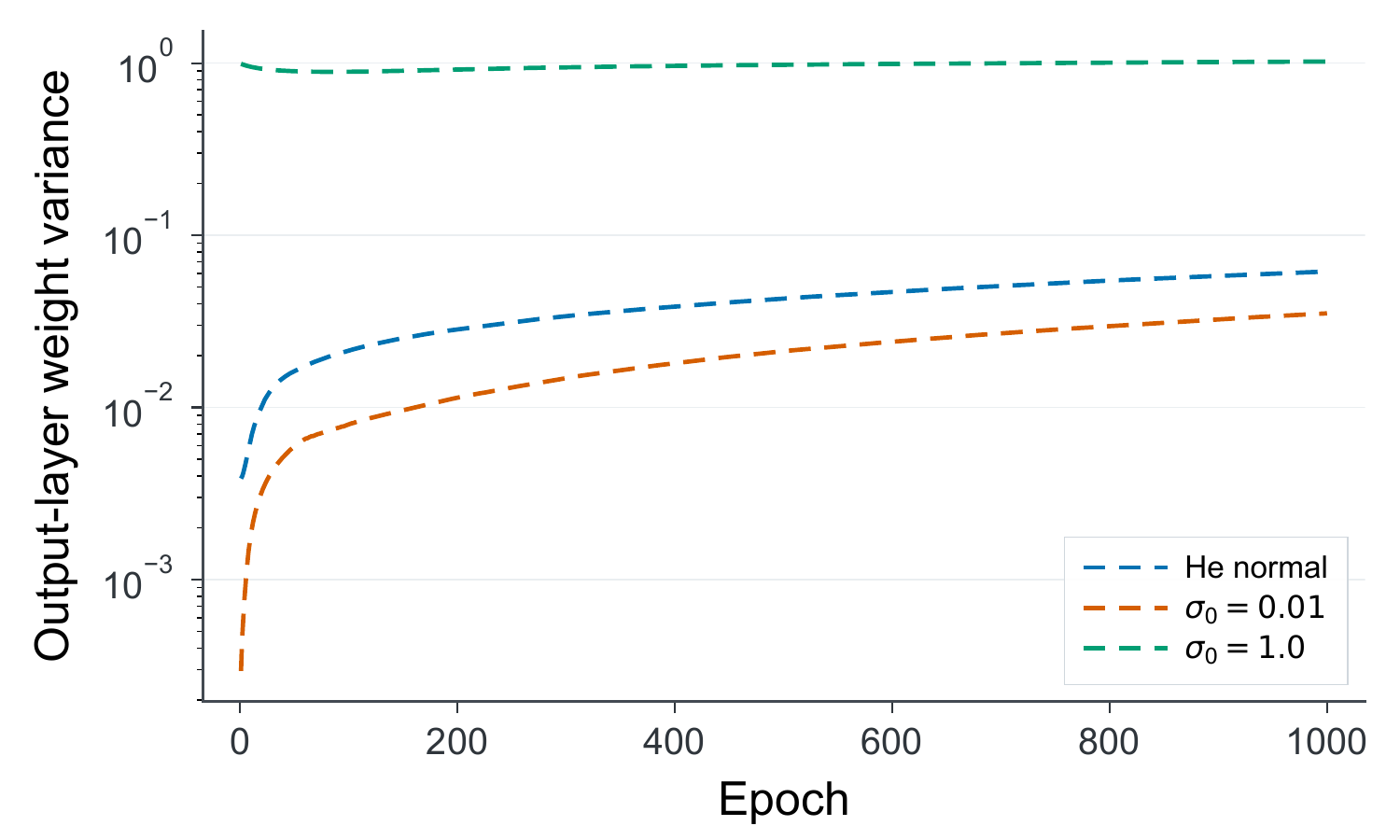
}

&
\plotpanel{h}{
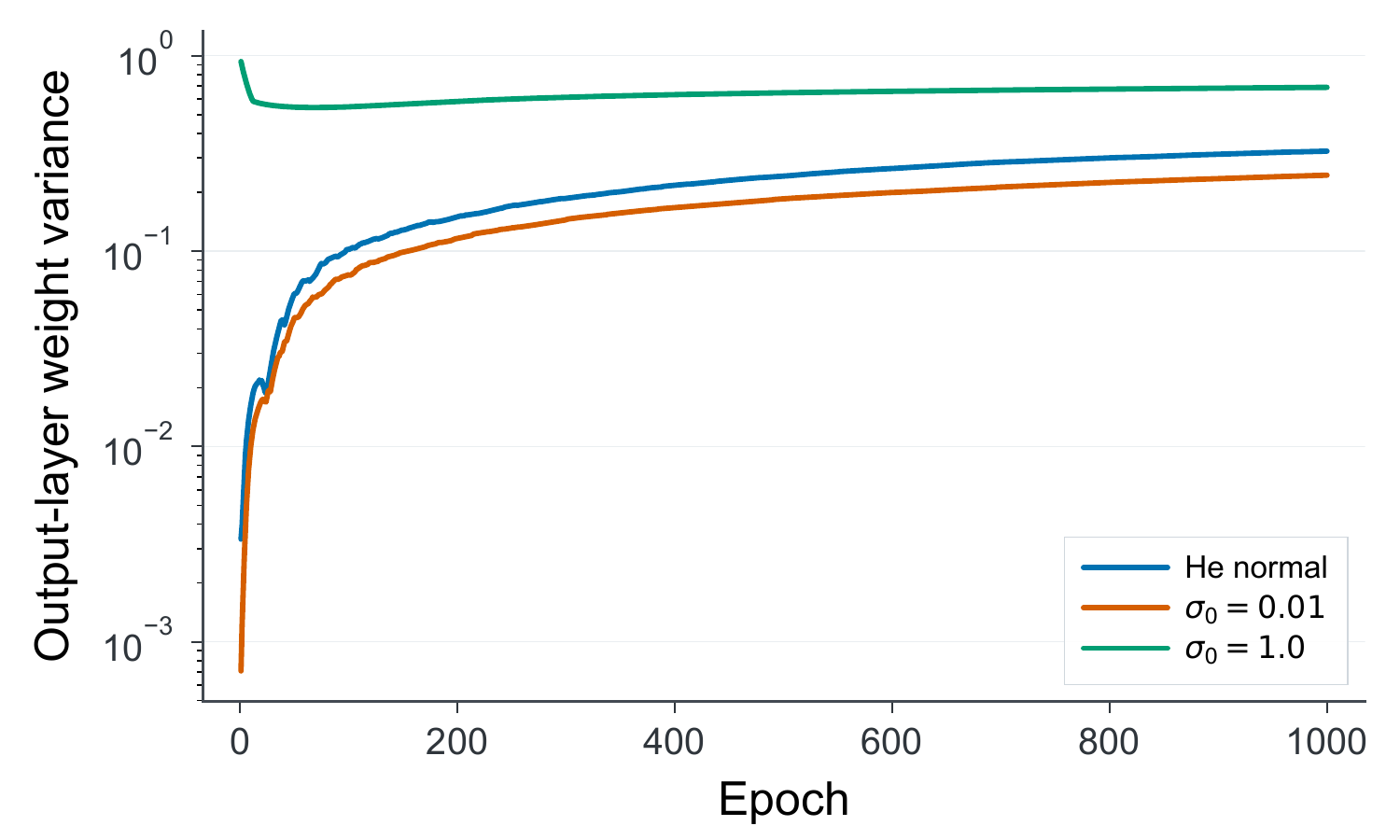
}

\end{tabular}

\endgroup
\caption{Time evolution of the output-layer weight variance for Abalone (a-d) and VGG (e-h). The results compare conventional SGD and Adam with their VFA variants under He normal initialization and Gaussian initialization with standard deviations $\sigma_0=0.01$ and $\sigma_0=1.0$. Each curve represents the average over five independent runs. The vertical axis is shown on a logarithmic scale.}

\label{fig:variance_dynamics}
\end{figure}

Figure~\ref{fig:variance_dynamics} shows the time evolution of the output-layer weight variance for Abalone (panels (a-d)) and VGG (panels (e-h)) under three different initialization conditions. We compare conventional SGD and Adam with their corresponding VFA algorithm. The dashed curves represent the original optimizers, while the solid curves represent the optimizers with VFA. Each curve averages five independent runs, and the vertical axis is logarithmic.

We first focus on the SGD optimizer. As shown in Figure.~\ref{fig:variance_dynamics}, particularly for the small initialization standard deviation ($\sigma_0=0.01$), the time evolution of the output-layer weight variance is accelerated by VFA compared with conventional SGD (panels (a, b) and (e, f)). This behavior is consistent with the faster improvement in test $R^2$ for Abalone and test accuracy for VGG, as observed in Figures.~\ref{fig:regression} and \ref{fig:classification} respectively. Furthermore, after the early stage, the weight variance changes more slowly, suggesting the system approaches a more stable variance state. In particular, for Abalone, the weight variance initialized with $\sigma_0=0.01$ approaches the variance level observed under He normal initialization more rapidly when VFA is applied. These results suggest that accelerating the learning process through variance feedback also accelerates the time evolution of the weight variance, potentially allowing the system to approach a desired variance more efficiently. This behavior is qualitatively consistent with the quasi-stationary perspective of our previous work, although the existence of a quasi-stationary state is not established by the present simulations. We next focus on Adam. Since the theoretical framework developed in our previous work is based on SGD, it does not directly provide a prediction of quasi-stationary states for Adam. Nevertheless, as shown in Figure~\ref{fig:variance_dynamics}, VFA also accelerates the time evolution of the output-layer weight variance in several cases compared with conventional Adam. This behavior is consistent with the faster improvement in test $R^2$ for Abalone and test accuracy for VGG observed in the previous sections. In particular, for VGG under He normal initialization, VFA substantially changes the time evolution of weight variance while improving both learning speed and final test accuracy. These observations suggest a close relationship between the time evolution of weight variance and the improvement in learning dynamics using Adam optimizer.

\section{Discussion}
In this work, we developed the Variance-Feedback Acceleration (VFA) algorithm, which accelerates the learning process by using the one-step change in the layer-wise statistical variance of weights as an online feedback signal. 

First, we studied the effectiveness of VFA using regression and classification problems. For SGD, VFA accelerates training when the initialization variance is small, particularly at $\sigma_0=0.01$. Under this small-variance initialization, conventional SGD often shows a long period of slow learning during the early stages, whereas VFA shortens this period and allows the system to reach higher test $R^2$ or test accuracy more rapidly. In particular, VFA achieves a 9.38-times acceleration for Abalone with SGD. For the classification problems, SGD with VFA achieves approximately 1.4-1.5-times acceleration under $\sigma_0=0.01$ initialization across DNN3, CNN2, and VGG. In contrast, when the initialization variance is large ($\sigma_0=1.0$), VFA generally provides little additional acceleration for SGD and can even reduce test accuracy, as observed for CNN2. One possible physical interpretation is that excessively large initial weights can lead the learning process toward unfavorable regions of the nonconvex loss landscape. In such cases, accelerating the parameter updates does not necessarily guide the system toward a better local minimum. This suggests that the effectiveness of VFA also depends on the initial conditions. Furthermore, under He normal initialization, SGD with VFA yields almost the same learning curves as conventional SGD for DNN3, CNN2, and VGG. As discussed in our previous work \cite{horii2026optimal}, the theoretically optimal initialization variance has a dimension-dependent scaling similar to that of He initialization. Therefore, He initialization may already provide an appropriate variance scale for SGD. Thus, the additional effect of variance-feedback acceleration is small.

Interestingly, Adam has different behavior from SGD. Over the tested settings, Adam with VFA generally achieves higher or comparable test accuracy and test $R^2$ than conventional Adam. In particular, for VGG with He normal initialization, VFA achieves an 11.35-times acceleration, while the maximum mean test accuracy increases from approximately 71.75\% to 79.41\%, corresponding to an improvement of approximately 8 percentage points. This result suggests that dynamically modifying the layer-wise learning rate can change the optimization trajectory rather than simply accelerating the original trajectory. In a nonconvex loss landscape, such changes may allow the learning process to explore different regions of the parameter space and reach local minima related to higher test accuracy. Therefore, VFA may improve not only the learning speed but also the final accuracy by modifying the learning trajectory. Similar acceleration effects are observed in regression problems. For example, Adam with VFA achieves a 9.53-times acceleration for Auto MPG under $\sigma_0=0.01$ initialization.

Second, we studied the sensitivity of the acceleration factor $\exp(cR_{\ell,t}^{d})$ to the feedback parameters $c$ and $d$. The numerical results show that the acceleration effect is maintained across several combinations of these parameters. This indicates that VFA does not depend strongly on a single parameter setting. In particular, $d=0.5$ gives faster learning in several cases. This can be understood from the behavior of the acceleration factor. For $0<R_{\ell,t}<1$, a smaller exponent $d$ produces a larger acceleration factor when the process is close to steady state. Therefore, as the temporal change in weight variance becomes smaller, the learning-rate amplification can remain effective for a longer period when $d<1$. This acceleration effect may explain why smaller values of $d$ sometimes achieve faster learning and higher test accuracy or test $R^2$. Nevertheless, as $R_{\ell,t}\to0$, the acceleration factor approaches unity, and the effective learning rate returns to that of the original optimizer. Thus, VFA is designed to provide stronger acceleration when the weight variance is changing while gradually reducing its influence as the variance becomes more stable. One advantage of this algorithm is that it can reduce excessive learning-rate amplification near convergence of the learning process. Furthermore, this adaptive process is automatically controlled by information obtained from the time evolution of the weight variance itself, without manual intervention to reduce acceleration.

Finally, we studied the time evolution of the output-layer weight variance. For SGD, particularly under $\sigma_0=0.01$ initialization, VFA accelerates the increase in weight variance compared with conventional SGD. The rate of change in weight variance decreases over time, suggesting relaxation toward a stable variance level. Interestingly, the variance tends to increase from small initialization ($\sigma_0=0.01$), whereas it tends to decrease from large initialization ($\sigma_0=1.0$) in SGD. This behavior suggests the possibility that the weight variance approaches a characteristic value from different initial conditions over sufficiently long learning times. This picture is consistent with the quasi-stationary perspective of our previous theoretical work, in which the weight distribution approaches a stable distribution under appropriate assumptions. However, these simulations do not establish that the different initialization conditions converge to the same variance, particularly for the nonconvex networks considered here. Furthermore, for Adam, VFA also changes the time evolution of weight variance, especially for VGG, where large improvements in learning speed and test accuracy are observed. Although the previous quasi-stationary SGD theory does not directly apply to Adam, these observations suggest a close relationship between the time evolution of weight variance and the acceleration of the learning process.

A possible direction for future work is to develop a stopping criterion using statistical information obtained during the learning process. Although the time evolution of weight variance provides useful information for controlling the learning rate, it does not necessarily indicate when training should be stopped. In particular, the validation loss can increase even while the weight variance continues to change. Therefore, studying which statistical quantities can provide useful information about the appropriate stopping point, and developing a theoretical framework for such stopping criteria, would be an interesting direction for future research.
\section*{Acknowledgements}
H.H. acknowledges the support of the Agence Nationale de la Recherche through the MilaDy project, Grant No. ANR-25-CE51-0077-02.

\bibliographystyle{IEEEtran}
\bibliography{NN.bib}


\end{document}